\ifdefined\pdfminorversion\pdfminorversion=7\relax\fi
\documentclass[10pt,twocolumn,letterpaper]{article}
\usepackage[pagenumbers]{cvpr}

\usepackage{cuted} 
\usepackage[breakable]{tcolorbox} %
\usepackage{multirow}

\makeatletter
\@ifpackageloaded{lineno}{%
  \providecommand*{\@LN@col}{\def\@LN@column}%
  \newcommand*{\supp@tagbalancedcolumn}[2]{%
    \patchcmd{\@addviper}{\box#1\vss}
      {\protected@write\@auxout{}{\string\def\string\@LN@column{#2}}\box#1\vss}
      {}{\PackageWarningNoLine{supplement}{Could not tag balanced column #2 for lineno}}}
  \supp@tagbalancedcolumn{\cuted@@tempbox@a}{1}%
  \supp@tagbalancedcolumn{\cuted@@varbox@a}{2}%
}{}
\makeatother
\usepackage{currfile} 

\usepackage{caption} 

\usepackage{colortbl,tabularx} %

\usepackage{placeins}

\usepackage{siunitx}

\definecolor{cvprblue}{rgb}{0.21,0.49,0.74}
\usepackage[pagebackref,breaklinks,colorlinks,allcolors=cvprblue]{hyperref}
\hypersetup{pdftitle={ActRehearse: Training-Free Robot Manipulation Video Generation via Simulated Action Replay},pdfauthor={Yilu Sun, Weicheng Fang, Chengbing Ying, Zaiyang Song, Nanfei Ye, Lingyi Du, Yu Liu, Xunzhao Yin, Yu Li}}
\title{ActRehearse: Training-Free Robot Manipulation\\Video Generation via Simulated Action Replay}
\author{%
 Yilu Sun$^{1,*}$\quad Weicheng Fang$^{1,*}$\quad Chengbing Ying$^{1,*}$\quad Zaiyang Song$^1$\\[1pt]
 Nanfei Ye$^2$\quad Lingyi Du$^1$\quad Yu Liu$^2$\quad Xunzhao Yin$^1$\quad Yu Li$^{1,\dagger}$\\[3pt]
 {\normalsize $^1$Zhejiang University\qquad $^2$Li Auto Inc.}\\[1pt]
 {\small $^*$Equal contribution\qquad $^\dagger$Corresponding author: Yu Li (\href{mailto:li.yu@zju.edu.cn}{\texttt{li.yu@zju.edu.cn}})}%
}
\begin{document}
\input{sec/teaser_title}
\makeatletter
\patchcmd{\@maketitle}{0.995\linewidth}{\linewidth}{}{}
\patchcmd{\pipeline@originalmaketitle}{\vskip .375in}{\vskip 0pt}{}{}
\patchcmd{\pipeline@originalmaketitle}{\vspace*{24pt}}{\vspace*{10pt}}{}{}
\patchcmd{\pipeline@originalmaketitle}{\vspace*{12pt}}{}{}{}
\patchcmd{\@maketitle}{\vspace{8pt}}{}{}{}
\makeatother
\maketitle
\begin{abstract}
Pretrained video models offer a promising approach to modeling robot–environment interactions in embodied intelligence by synthesizing future scenes from robot actions. However, video models can generate visually plausible sequences with physically inconsistent robot–object interactions, while reconstruction-based simulation remains sensitive to errors in scene geometry and physical properties. We introduce ActRehearse, a framework that explicitly computes robot–object interactions during condition construction for video generation. It reconstructs a manipulation scene from an initial image and metric scene cues without predefined object assets, combining observation-based geometric fitting, functional-orientation constraints, and stable initialization to preserve image alignment and support stability. We then simulate the given robot motion in this scene, applying bounded auxiliary forces and torques to manipulated objects to mitigate interaction errors caused by modeling inaccuracies. We render the robot motion and resulting object responses together into a condition video for a frozen pretrained video generator, separating interaction computation from appearance synthesis. We evaluate ActRehearse across 600 episodes from RoboTwin, RoboDojo, and DROID with two video generators. With MiniMax H3, ActRehearse exceeds the strongest evaluated baseline by 6.23 points in mean WorldArena Overall score.
\end{abstract}

\section{Introduction}
\label{sec:intro}

Predicting how an agent’s actions will change its environment is a central challenge in embodied intelligence. Advances in pretrained video generation have improved visual quality and temporal coherence~\citep{draft19,draft17,draft18}, providing a foundation for robot manipulation video synthesis. In this setting, videos generated from an initial image and a robot motion sequence must capture both the robot’s movement and the responses of the manipulated objects. While the robot’s motion is given, the resulting object responses depend on contact and support relationships in the observed scene. Visual realism alone therefore does not ensure physically consistent robot–object interactions~\citep{draft29,draft30}.

Prior work predicts future observations from robot actions and scene images~\citep{draft52,draft42,draft51} or guides video generation using trajectories, optical flow, and visual representations of robot or object motion~\citep{draft1,draft2,draft3,draft14,draft15}. When the motion condition specifies only robot motion, the generator must infer object responses. Consequently, a generated video may faithfully reproduce the robot’s trajectory yet depict an incorrect manipulation outcome (Figure~\ref{fig:teaser}).

To make object responses explicit, some methods reconstruct the scene and simulate its dynamics before video synthesis~\citep{draft7,draft4,physomni,liao2026simpwm}. Simulation determines how objects move, while video models synthesize their appearance conditioned on the simulated motion~\citep{li2026generativerenderers}. Replaying a prescribed robot trajectory requires reconstructed objects to be aligned with the initial image and stably supported. Visually aligned objects may lack stable support and move before the robot acts, altering subsequent robot–object contact along the prescribed trajectory. Even after stable initialization, errors in reconstructed geometry and physical parameters can lead to incorrect object responses during replay.

\begin{figure*}[!t]
\centering
\includegraphics[width=\textwidth]{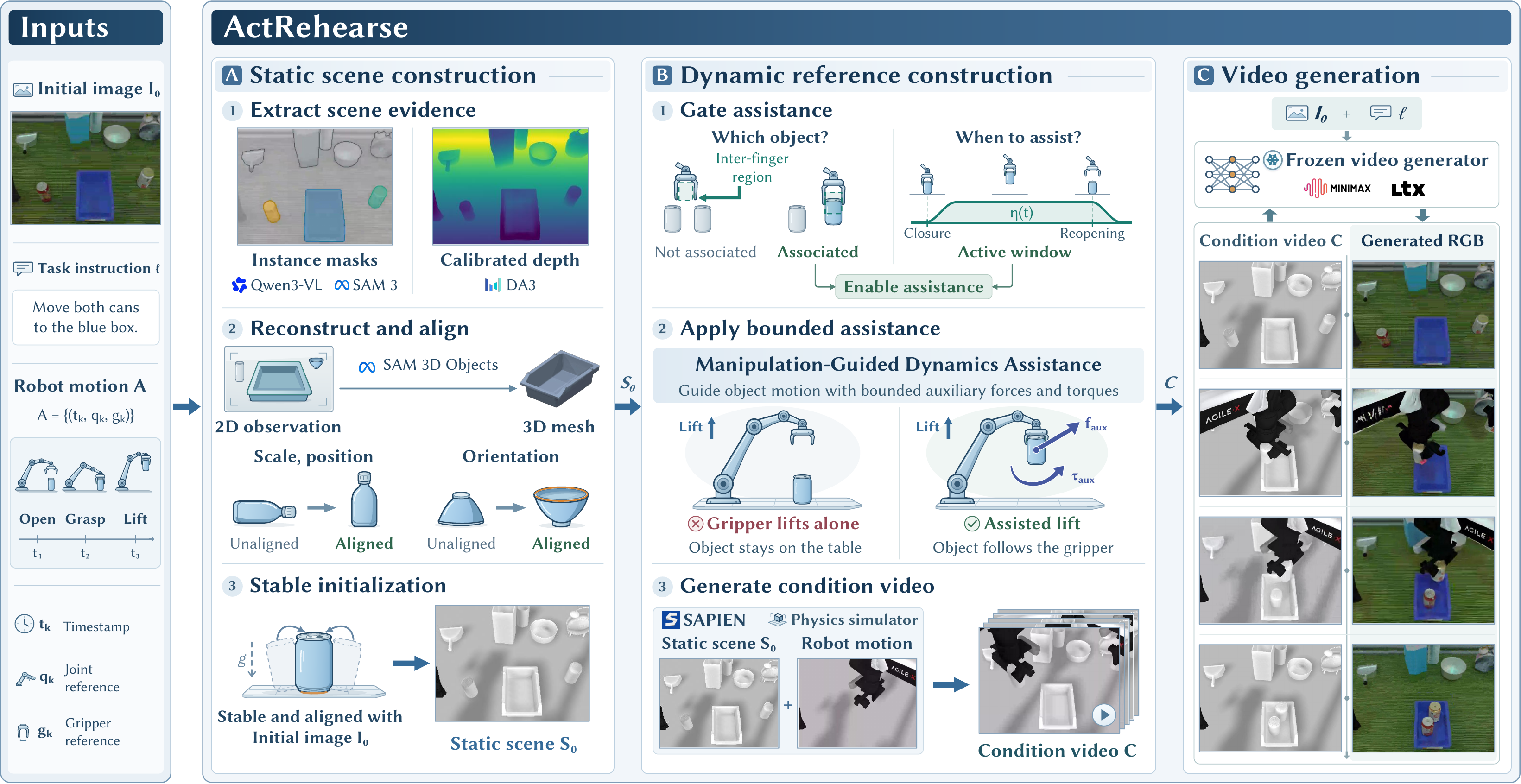}
\caption{\textbf{Overview of ActRehearse.} Given an initial image \(I_0\), a task instruction \(\ell\), and robot motion \(A\), ActRehearse constructs a condition video \(C\) to guide a frozen video generator. \textbf{(A) Static Scene Construction} extracts instance masks, calibrates depth estimates, reconstructs and aligns object meshes, and stabilizes and refits object poses to obtain the static scene \(S_0\). \textbf{(B) Dynamic Reference Construction} replays robot motion in SAPIEN and activates bounded auxiliary forces and torques within closure-to-reopening intervals, with object–gripper associations determined by contact and proximity evidence. The simulated robot motion and object responses are rendered together into \(C\). \textbf{(C) Video Generation} conditions the frozen video generator on \(I_0\), \(\ell\), and \(C\) to synthesize the final RGB video.}
\label{fig:method_overview}
\end{figure*}

We introduce ActRehearse, which simulates robot–object interactions in a reconstructed scene and uses both robot motion and the resulting object responses to guide video generation (Figure~\ref{fig:method_overview}). We stabilize reconstructed objects under gravity and contact constraints while preserving their alignment with the initial image. During replay, Manipulation-Guided Dynamics Assistance applies bounded auxiliary forces and torques to manipulated objects to mitigate interaction errors caused by modeling inaccuracies. Rendering the simulated robot motion and object responses together yields a condition video that conveys their relative motion and interaction timing to a frozen video generator.

We evaluate ActRehearse on 600 episodes from two simulated datasets (RoboTwin and RoboDojo) and one real-world dataset (DROID). With either MiniMax H3 or LTX, ActRehearse achieves higher mean and minimum WorldArena Overall scores across the three datasets than any evaluated baseline.

Our contributions are threefold.
\begin{enumerate}
    \item We introduce ActRehearse, which separates interaction computation from appearance synthesis by conditioning a frozen video generator on robot motion and explicitly simulated object responses. The framework requires no additional training.
    \item We develop a manipulation-scene reconstruction method that combines observation-based geometric fitting, functional-orientation constraints, and stable initialization to preserve alignment with the initial image and support stability. Reconstructing objects from the initial observation without predefined object assets supports cross-dataset generalization.
    \item We develop Manipulation-Guided Dynamics Assistance, which limits activation to intervals between gripper closure and reopening and selects objects using contact and proximity cues. It applies bounded auxiliary forces and torques to mitigate modeling-induced interaction errors during simulation.
\end{enumerate}

\section{Related Work}
\label{sec:related}

\subsection{Action and Motion Conditioning}

Action-conditioned world models take scene images and robot actions as input and predict future video frames~\citep{dw05,draft52,draft51}. Related work also controls motion in generated videos through specified trajectories, optical flow, or motion transferred from reference videos~\citep{draft31,draft32,draft53,draft15}. For interaction prediction, several methods describe hand, robot, or object motion directly in image space. InterDyn predicts scene dynamics from an initial image and mask sequences specifying the motion of a driving hand or object~\citep{draft1}. In its forward mode, Masked Visual Actions predicts scene responses from a reference image and RGB videos masked to retain only the robot~\citep{draft2}. FlowWAM conditions future video generation on target optical flow sequences in its world-model mode~\citep{draft3}. In robot manipulation settings where the motion condition specifies only the robot, the model must still infer how objects respond to contact. Faithfully reproducing robot motion does not by itself ensure physically plausible object responses.

To improve physical consistency, PhysisForcing supervises video model features using point trajectories and inter-region relations~\citep{draft16}. DreamTrue renders robot actions into image-space conditions and uses counterfactual post-training with a learned video reward model to improve interaction predictions~\citep{li2026dreamtrue}. PhysCtrl learns a generative model of 3D point trajectories from simulation data using physics-based losses, then uses trajectories conditioned on material parameters and external forces to guide video generation~\citep{draft37}. These advances improve physical plausibility, but physically incorrect interactions can persist even after reward-guided post-training~\citep{li2026dreamtrue}. This motivates conditioning video generation on both robot motion and object responses.

\subsection{Scene Reconstruction and Simulation}

Scene reconstruction provides object geometry and spatial layout for physical simulation. Prior work reconstructs articulated assets from images~\citep{draft48,draft47,draft49}, while RialTo builds digital twins through scanning and user-guided scene construction~\citep{draft50}. SceneRig couples image-guided pose refinement with physical validation to improve object placement and stability for policy evaluation and trajectory replay~\citep{draft46}. For a fixed robot trajectory, shifts in object pose before replay can alter subsequent robot–object contact~\citep{draft46}. ActRehearse therefore verifies that reconstructed objects are stably supported and aligned with the initial image before replay.

Simulation results can be rendered directly or used to condition video generation. PhysGen combines image-space rigid-body simulation with video diffusion refinement~\citep{draft7}, while PhysGen3D simulates reconstructed 3D scenes and produces videos through physically based rendering~\citep{draft8}. WonderPlay uses coarse simulated dynamics to guide video generation, then updates the dynamic 3D scene using the generated video~\citep{li2025wonderplay}. To guide video generators, 3DPhysVideo uses simulated point-cloud renderings~\citep{draft5}, PhysOmni derives depth, optical flow, and object masks from simulation~\citep{physomni}, and RealWonder uses simulated optical flow and coarse RGB previews~\citep{draft4}. For robot manipulation, RoboRender uses a generator fine-tuned on real robot videos to convert simulated depth videos, RGB videos showing only the robot, and language instructions into realistic RGB videos~\citep{draft6}. ProxyUp uses existing simulated or recorded proxy videos to guide a pretrained generator without additional training~\citep{zhou2026proxyup}. For conditions constructed through reconstruction and simulation, errors in geometry and estimated physical parameters can lead to incorrect object responses~\citep{draft5}. When replaying a fixed robot trajectory, ActRehearse uses manipulation-guided dynamics assistance to mitigate these interaction errors, then renders the robot motion and object responses together into a condition video for a frozen video generator.

\section{Method}
\label{sec:method}

Given an initial image \(I_0\), a task instruction \(\ell\), and a robot motion sequence \(\mathcal{A}=\{(t_k,q_k,g_k)\}\) consisting of timestamped joint and gripper references, we construct a condition video \(C\) for a frozen video generator. Here, \(t_k\), \(q_k\), and \(g_k\) denote the timestamp, joint configuration, and gripper command at sample \(k\), respectively. Scene reconstruction also uses camera calibration, robot geometry, and available metric geometric references. We first reconstruct the manipulation scene and align object geometry with \(I_0\). We then stabilize the objects while preserving this alignment to obtain the static scene \(S_0\). Starting from \(S_0\), we replay the robot motion in simulation with manipulation-guided dynamics assistance, applying bounded auxiliary forces and torques to mitigate interaction errors caused by modeling inaccuracies. We render the simulated robot motion and object responses together to obtain the condition video \(C\). The frozen video generator uses \(I_0\), \(\ell\), and \(C\) to synthesize the final video. All pretrained models and adapters remain frozen.

\subsection{Static Scene Construction}
\label{sec:method_scene}

\paragraph{Scene evidence and action--object association.}
Constructing an interactive scene from \(I_0\) requires identifying and segmenting objects and determining which objects the robot manipulates. Qwen3-VL~\citep{draft54} predicts object descriptions and coarse bounding boxes from \(I_0\) and the task instruction. The descriptions serve as prompts for SAM~3~\citep{draft55}, while bounding-box overlap associates candidate masks with the identified instances. Since 2D masks alone do not determine object--gripper spatial relationships, we calibrate depth predictions from Depth Anything~3~\citep{draft56} using available metric observations or known geometry to obtain \(D_{\mathrm{ref}}\). We obtain the tabletop support plane from known table geometry or estimate it from available depth observations. We back-project valid depth pixels within each object mask using the calibrated camera parameters to obtain a 3D point cloud of its visible surface for geometric fitting. We identify closure-to-reopening intervals from the gripper references and use forward kinematics with the joint references and robot geometry to locate the inter-finger region during the initial approach. Its projected overlap with each instance mask and its 3D distance to the visible object surface are used to check whether an object has been identified in the intended manipulation region. This mask overlap also guides object selection for dynamics assistance when multiple objects are close to the gripper.

\paragraph{Object reconstruction and alignment.}
Given the instance masks, SAM~3D Objects~\citep{draft57} reconstructs object meshes and an initial scene layout from \(I_0\). We refine each object's scale, position, and orientation by fitting a positive uniform scale \(s_i\), a rotation \(R_i\), and a translation \(\mathbf{t}_i\), mapping a source-mesh point \(\mathbf{x}_O\) to world coordinates as \(\mathbf{x}_W=s_iR_i\mathbf{x}_O+\mathbf{t}_i\). Since similar silhouettes can correspond to different 3D scales and positions, we use calibrated depth to further constrain geometric fitting. We refine the uniform scale, position, and orientation within prescribed bounds, using silhouette error and depth residuals to guide fitting.

Silhouette and depth agreement alone may leave the orientation of functional structures ambiguous, particularly under occlusion or unreliable depth. We therefore use functional surfaces visible in \(I_0\) to further constrain orientation during fitting. Qwen identifies surfaces such as openings and bases, ray probing identifies the corresponding unit axis \(\mathbf{a}_i\) in source-mesh coordinates, and local depth provides evidence of surface orientation and concavity. Together, these cues define an admissible cone \(\Omega_i\) of axis directions in world coordinates. We require:
\begin{equation}
R_i\mathbf{a}_i\in\Omega_i.
\label{eq:functional_orientation}
\end{equation}
This constraint keeps the transformed functional axis consistent with the observed surface orientation. We enforce it during both geometric fitting and stable initialization.

\paragraph{Stable initialization.}
Errors in underside geometry or contact configuration can cause visually aligned objects to fall, slide, or tip before robot motion begins. We briefly simulate object motion under gravity and contact to generate pose candidates, discarding those that deviate excessively from the initial pose. To limit misalignment caused by settling, we refit the remaining candidates to \(I_0\) under the preceding observation constraints and reassess their stability. If pose correction alone does not provide stable support, we may attach a small, non-rendered supplementary collision shape to objects confirmed to rest directly on the tabletop. Finally, we jointly verify image alignment and physical stability in the complete scene to obtain the static scene \(S_0\). We begin action replay from this same scene state, avoiding pose discontinuities from reinitialization.

\subsection{Dynamic Reference Construction}
\label{sec:method_replay}

\paragraph{Manipulation-Guided Dynamics Assistance.}
Errors in reconstructed geometry and physical parameters can lead to unintended object responses in simulation. We replay the recorded joint and gripper references on their original timeline in SAPIEN~\citep{draft59} with PhysX~\citep{draft61}. Manipulation-guided dynamics assistance applies bounded auxiliary forces and torques to mitigate interaction errors caused by these mismatches. During replay, assistance can be activated only within intervals from gripper closure to reopening. Within each interval, we select an object based on its proximity to the inter-finger region, prioritizing candidates with finger contact, and activate assistance once an association is established. We write \(T_{AB}\) for a rigid transform from frame \(B\) to frame \(A\), where \(W\), \(G\), and \(O\) denote the world, gripper, and simulation body frames. For a single object--gripper association, we record the object pose relative to the reference gripper at activation time \(t_a\) and hold this relative transform fixed while the association remains active. The target object pose is then given by:
\begin{equation}
\begin{aligned}
T_{GO}&=\left[T^{\mathrm{ref}}_{WG}(t_a)\right]^{-1}T_{WO}(t_a),\\
T^*_{WO}(t)&=T^{\mathrm{ref}}_{WG}(t)T_{GO}.
\end{aligned}
\label{eq:grasp_target}
\end{equation}

Here, \(T^{\mathrm{ref}}_{WG}(t)\) is computed from the joint references through forward kinematics, and \(T_{WO}(t_a)\) is the simulated object pose at activation. Let \(\mathbf{x}\), \(R\), \(\mathbf{v}\), and \(\boldsymbol\omega\) denote the object's center-of-mass position, body orientation, and linear and angular velocities. All vectors are expressed in world coordinates, and \(R\) maps body coordinates to world coordinates. Starred quantities denote target states, with the local center-of-mass offset included when converting the target body pose to \(\mathbf{x}^*\). We compute auxiliary forces and torques as
\begin{equation}
\begin{aligned}
\mathbf{u}_x&=k_p(\mathbf{x}^*-\mathbf{x})+k_d(\mathbf{v}^*-\mathbf{v})-\mathbf{g},\\
\mathbf{u}_R&=k_R\operatorname{Log}(R^*R^\top)^\vee+k_\omega(\boldsymbol\omega^*-\boldsymbol\omega),\\
\mathbf{f}_{\mathrm{aux}}&=\eta(t)m\,\operatorname{sat}_{a_{\max}}(\mathbf{u}_x),\\
\boldsymbol\tau_{\mathrm{aux}}&=\eta(t)I_W\,\operatorname{sat}_{\beta_{\max}}(\mathbf{u}_R).
\end{aligned}
\label{eq:assist}
\end{equation}

The target linear velocity accounts for both translation and rotation of the reference gripper. The terms \(\mathbf{u}_x\) and \(\mathbf{u}_R\) are translational and rotational acceleration-level feedback commands, respectively. Here, \(m\) is the simulated mass, \(I_W\) is the inertia tensor about the center of mass expressed in world coordinates, \(\mathbf{g}\) is gravitational acceleration, and the \(k\) terms are feedback gains. \(\operatorname{Log}(\cdot)^\vee\) maps the relative rotation to a rotation-error vector. Gravity compensation reduces the load supported by contact. The operator \(\operatorname{sat}_c\) clips a vector's Euclidean norm to \(c\), with \(a_{\max}\) and \(\beta_{\max}\) bounding the translational and rotational feedback commands, respectively. The coefficient \(\eta(t)\in[0,1]\) controls smooth activation and deactivation.

The simulator integrates the auxiliary forces and torques alongside gravity and contact effects, without directly overwriting object poses or velocities. Assistance fades upon gripper reopening and stops when position error or excessive penetration persists beyond the prescribed duration. Implementation details are provided in the supplement.

\paragraph{Condition Video Construction and Video Generation.}
We render the simulated robot and object states at frame times \(t_j\) to form the condition video \(C=\{C_j\}_{j=1}^{N}\), where \(N\) is the number of rendered frames. This video explicitly depicts their relative motion and interaction timing:
\begin{equation}
\begin{aligned}
C_j&=\mathcal{R}\!\left(S_{\mathrm{robot}}(t_j),S_{\mathrm{objects}}(t_j);K,T_{WC}\right),\\
\widehat{V}&=G_\theta(I_0,\ell,C;\xi),\qquad\theta\ \text{fixed}.
\end{aligned}
\label{eq:render}
\end{equation}

We render the simulated robot and object states with simplified materials under a shared camera and timeline. Here, \(\mathcal{R}\) is the renderer, \(K\) the camera intrinsics, \(T_{WC}\) the camera-to-world transform, and \(\xi\) the sampling randomness; \(G_\theta\) generates \(\widehat{V}\) with fixed parameters \(\theta\). The condition video \(C\) provides motion conditioning, while \(I_0\) and \(\ell\) provide appearance and task conditioning. We use MiniMax~H3~\citep{draft60} and distilled LTX-2.5-22B with pretrained Layout-To-Render IC-LoRA~\citep{draft62}. All models and adapters remain frozen. For long sequences generated with H3, we process overlapping temporal windows and stitch the outputs to limit peak memory demand and per-pass inference cost. Model configurations, conditioning interfaces, and windowing settings are provided in the supplement.

\begin{table*}[!t]
\centering
\caption{\textbf{Cross-dataset performance.} Mean and Min. denote the mean and minimum overall score across the three datasets. Parenthesized gains are relative to the strongest baseline for each summary. \textbf{Bold} and \underline{underline} indicate the best and second-best scores per dataset and metric, or per summary. $\dagger$ marks a dataset included in the method's training data.}
\label{tab:main}
\footnotesize
\definecolor{arink}{HTML}{29495F}
\definecolor{arours}{HTML}{F0F5F9}
\definecolor{arheader}{HTML}{F2F4F6}
\definecolor{arsummary}{HTML}{EDF1F5}
\definecolor{arsummaryours}{HTML}{DDEBF4}
\definecolor{argain}{HTML}{286650}
\definecolor{arline}{HTML}{B7C6D2}
\setlength{\tabcolsep}{2pt}
\renewcommand{\arraystretch}{1.12}
\begin{tabularx}{\linewidth}{@{}l*{2}{>{\centering\arraybackslash}X}l*{7}{>{\centering\arraybackslash}X}@{}}
\arrayrulecolor{arink}\toprule[0.8pt]
& \multicolumn{2}{c}{\textcolor{arink}{\textbf{Across datasets}}} & & \multicolumn{3}{c}{\textcolor{arink}{\textbf{Interaction \& geometry}}} & \multicolumn{3}{c}{Visual \& temporal} & \\
\arrayrulecolor{arline}\cmidrule(lr){2-3}\cmidrule(lr){5-7}\cmidrule(lr){8-10}
\multirow{2}{*}{Method}
 & \multirow{2}{=}{\centering\textcolor{arink}{\textbf{Mean}}}
 & \multirow{2}{=}{\centering\textcolor{arink}{\textbf{Min.}}}
 & \multirow{2}{*}{Dataset}
 & Physics & \multirow{2}{=}{\centering\scriptsize Controllability}
 & 3D & Visual & Content & Motion & \multirow{2}{=}{\centering Overall} \\
 & & & & Adherence & & Accuracy & Quality & Consistency & Quality & \\
\midrule
\rowcolor{arheader}
\multicolumn{11}{@{}l@{}}{\strut\textit{Action-conditioned models}} \\
 & \cellcolor{arsummary} & \cellcolor{arsummary} & RoboTwin$^{\dagger}$ & \textbf{64.65} & \textbf{84.45} & \textbf{95.65} & 61.67 & 64.07 & \underline{31.73} & \cellcolor{arsummary}64.13 \\
 & \cellcolor{arsummary} & \cellcolor{arsummary} & RoboDojo & 41.40 & 59.10 & 86.65 & 45.07 & 57.50 & 29.73 & \cellcolor{arsummary}51.41 \\
\multirow{-3}{*}{FlowWAM~\citep{draft3}} & \cellcolor{arsummary}\multirow{-3}{*}{52.38} & \cellcolor{arsummary}\multirow{-3}{*}{41.59} & DROID & 22.65 & 54.30 & 66.50 & 40.60 & 48.40 & 23.30 & \cellcolor{arsummary}41.59 \\
\cmidrule(lr){1-11}
 & \cellcolor{arsummary} & \cellcolor{arsummary} & RoboTwin$^{\dagger}$ & 37.25 & 71.95 & 75.70 & 45.33 & 61.83 & \textbf{32.03} & \cellcolor{arsummary}52.51 \\
 & \cellcolor{arsummary} & \cellcolor{arsummary} & RoboDojo & 23.80 & 53.35 & 75.50 & 35.47 & 1.10 & 15.90 & \cellcolor{arsummary}30.85 \\
\multirow{-3}{*}{Dexmal DW05~\citep{dw05}} & \cellcolor{arsummary}\multirow{-3}{*}{42.49} & \cellcolor{arsummary}\multirow{-3}{*}{30.85} & DROID & 24.65 & 57.25 & 72.50 & 33.80 & 60.17 & 23.70 & \cellcolor{arsummary}44.12 \\
\cmidrule(lr){1-11}
 & \cellcolor{arsummary} & \cellcolor{arsummary} & RoboTwin & 10.90 & 50.65 & 86.70 & 32.67 & 2.73 & 8.57 & \cellcolor{arsummary}28.55 \\
 & \cellcolor{arsummary} & \cellcolor{arsummary} & RoboDojo & 49.00 & 66.15 & 94.95 & \textbf{66.30} & 64.27 & 29.83 & \cellcolor{arsummary}60.09 \\
\multirow{-3}{*}{MVA~\citep{draft2}} & \cellcolor{arsummary}\multirow{-3}{*}{49.76} & \cellcolor{arsummary}\multirow{-3}{*}{28.55} & DROID$^{\dagger}$ & \textbf{70.55} & 71.30 & 90.40 & 56.53 & \textbf{68.10} & \underline{23.80} & \cellcolor{arsummary}\textbf{60.65} \\
\midrule
\rowcolor{arheader}
\multicolumn{11}{@{}l@{}}{\strut\textit{Reconstruction-and-simulation methods}} \\
 & \cellcolor{arsummary} & \cellcolor{arsummary} & RoboTwin & 46.38 & 68.87 & 80.85 & 45.72 & 66.50 & 27.45 & \cellcolor{arsummary}54.08 \\
 & \cellcolor{arsummary} & \cellcolor{arsummary} & RoboDojo & 40.94 & 61.31 & 86.77 & 44.98 & 65.26 & \underline{29.87} & \cellcolor{arsummary}53.23 \\
\multirow{-3}{*}{RealWonder~\citep{draft4}} & \cellcolor{arsummary}\multirow{-3}{*}{51.99} & \cellcolor{arsummary}\multirow{-3}{*}{48.65} & DROID & 53.84 & 60.68 & 79.84 & 48.67 & 44.46 & 20.54 & \cellcolor{arsummary}48.65 \\
\cmidrule(lr){1-11}
 & \cellcolor{arsummary} & \cellcolor{arsummary} & RoboTwin & 28.81 & 54.65 & 75.41 & 36.91 & 57.13 & 31.15 & \cellcolor{arsummary}46.22 \\
 & \cellcolor{arsummary} & \cellcolor{arsummary} & RoboDojo & 60.15 & 58.20 & 90.81 & 42.03 & 60.93 & \textbf{30.04} & \cellcolor{arsummary}54.49 \\
\multirow{-3}{*}{\shortstack[l]{PhysOmni~\citep{physomni}\\(VACE)}} & \cellcolor{arsummary}\multirow{-3}{*}{50.21} & \cellcolor{arsummary}\multirow{-3}{*}{46.22} & DROID & 40.28 & 51.67 & 75.43 & 47.84 & \underline{65.86} & \textbf{24.28} & \cellcolor{arsummary}49.91 \\
\cmidrule(lr){1-11}
 & \cellcolor{arsummary} & \cellcolor{arsummary} & RoboTwin & 49.07 & 69.96 & 89.48 & 59.51 & 61.51 & 29.27 & \cellcolor{arsummary}57.86 \\
 & \cellcolor{arsummary} & \cellcolor{arsummary} & RoboDojo & 64.78 & 63.10 & 96.96 & 57.41 & 78.69 & 29.23 & \cellcolor{arsummary}63.05 \\
\multirow{-3}{*}{\shortstack[l]{PhysOmni~\citep{physomni}\\(LTX)}} & \cellcolor{arsummary}\multirow{-3}{*}{57.70} & \cellcolor{arsummary}\multirow{-3}{*}{52.18} & DROID & 55.43 & 65.40 & \underline{91.97} & 64.16 & 34.39 & 20.49 & \cellcolor{arsummary}52.18 \\
\midrule
\rowcolor{arink}
\multicolumn{4}{@{}l}{\strut\color{white}\textbf{Ours}} & \multicolumn{7}{r@{}}{\color{white}\textbf{No task-specific training}} \\
\rowcolor{arours}
 & \cellcolor{arsummaryours} & \cellcolor{arsummaryours} & RoboTwin & \underline{61.50} & \underline{83.35} & \underline{92.20} & \textbf{65.03} & \textbf{75.13} & 31.67 & \cellcolor{arsummaryours}\textbf{65.96} \\
\rowcolor{arours}
 & \cellcolor{arsummaryours} & \cellcolor{arsummaryours} & RoboDojo & \textbf{75.00} & \textbf{77.05} & \underline{97.15} & \underline{62.70} & \underline{81.93} & 29.37 & \cellcolor{arsummaryours}\textbf{68.03} \\
\rowcolor{arours}
\multirow{-3}{*}{\textcolor{arink}{\textbf{Ours (H3)}}} & \cellcolor{arsummaryours}\multirow{-3}{*}{\shortstack{\textcolor{arink}{\textbf{63.93}}\\[-1pt]{\scriptsize\textcolor{argain}{(+6.23)}}}} & \cellcolor{arsummaryours}\multirow{-3}{*}{\shortstack{\textcolor{arink}{\textbf{57.80}}\\[-1pt]{\scriptsize\textcolor{argain}{(+5.62)}}}} & DROID & 59.75 & \textbf{76.70} & 90.35 & \underline{64.30} & 51.70 & 21.73 & \cellcolor{arsummaryours}\underline{57.80} \\
\cmidrule(lr){1-11}
\rowcolor{arours}
 & \cellcolor{arsummaryours} & \cellcolor{arsummaryours} & RoboTwin & 59.80 & 82.00 & 90.65 & \underline{62.03} & \underline{73.10} & 30.90 & \cellcolor{arsummaryours}\underline{64.21} \\
\rowcolor{arours}
 & \cellcolor{arsummaryours} & \cellcolor{arsummaryours} & RoboDojo & \underline{74.40} & \underline{71.00} & \textbf{99.10} & 58.10 & \textbf{82.50} & 28.10 & \cellcolor{arsummaryours}\underline{66.33} \\
\rowcolor{arours}
\multirow{-3}{*}{\textcolor{arink}{\textbf{Ours (LTX)}}} & \cellcolor{arsummaryours}\multirow{-3}{*}{\shortstack{\textcolor{arink}{\underline{61.77}}\\[-1pt]{\scriptsize\textcolor{argain}{(+4.07)}}}} & \cellcolor{arsummaryours}\multirow{-3}{*}{\shortstack{\textcolor{arink}{\underline{54.78}}\\[-1pt]{\scriptsize\textcolor{argain}{(+2.60)}}}} & DROID & \underline{64.70} & \underline{71.65} & \textbf{94.30} & \textbf{67.30} & 33.63 & 19.17 & \cellcolor{arsummaryours}54.78 \\
\arrayrulecolor{arink}\bottomrule[0.8pt]
\end{tabularx}
\end{table*}

\begin{figure*}[!t]
    \centering
    \IfFileExists{fig/comparison.pdf}{%
        \includegraphics[width=\textwidth]{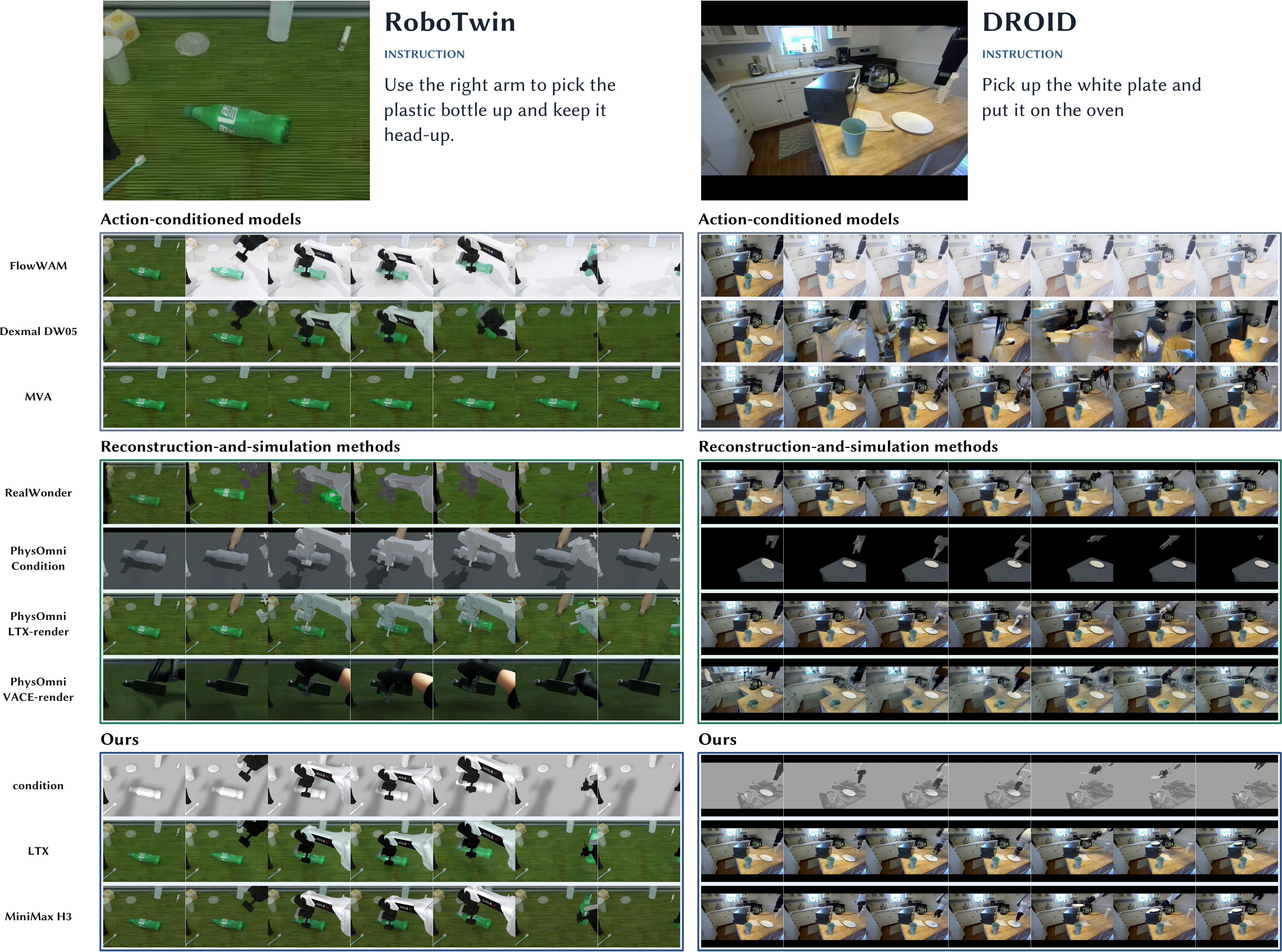}%
    }{%
        \fbox{\parbox[c][3in][c]{0.94\linewidth}{\centering\small Qualitative comparison of generated videos and reconstruction-based references.}}%
    }
    \caption{\textbf{Qualitative comparison on RoboTwin and DROID.} The top shows the initial observation and manipulation instruction for each task, while the rows below present reference sequences and generated videos from different methods.}
    \label{fig:comparison}
\end{figure*}

\section{Experiments}
\subsection{Experimental Settings}
\label{sec:experiments}
\paragraph{Datasets.}
To evaluate our method across different manipulation settings, we test on both simulated and real-world datasets with diverse robot types, objects, tasks, and camera viewpoints. The simulated datasets, RoboTwin~\citep{robotwin2} and RoboDojo~\citep{robodojo}, cover varied manipulation scenes and robot configurations, while DROID~\citep{droid} provides real-world demonstrations of robots interacting with objects. We randomly sample 200 demonstrations from each dataset for offline video prediction. Further dataset statistics and episode selection details are provided in the supplementary material.

For reconstruction-and-simulation methods, we use camera extrinsics estimated by DepthWorld~\citep{depthworld} for DROID and the original calibrations for the simulated datasets. We also provide the corresponding robot meshes and URDF models.

\paragraph{Evaluation metrics.}
We adopt WorldArena 2.0~\citep{draft30} as our evaluation benchmark, as it provides a more comprehensive evaluation of generated videos than visual fidelity alone. This is particularly relevant to robot manipulation, where prediction quality depends not only on appearance but also on plausible motion, temporal consistency, and physically coherent robot--object interactions. We organize the 15 metrics into six dimensions based on their evaluation focus: visual quality, motion quality, content consistency, physics adherence, 3D accuracy, and Controllability, enabling a structured analysis of different aspects of prediction quality. Each dimension score is computed as the arithmetic mean of its constituent metrics, while Overall is the unweighted mean of all 15 metrics. Supplementary Table~\ref{tab:dimensions} lists the metrics within each dimension and their corresponding evaluation focus.

\paragraph{Baselines.}
For comparison, we evaluate existing methods covering two representative approaches to robot manipulation video generation: predicting object responses from learned action-conditioned dynamics and constructing interaction conditions through scene reconstruction and physical simulation. These methods fall into two groups.

The first group, \textbf{action-conditioned models}, includes FlowWAM~\citep{draft3}, Dexmal DW05~\citep{dw05}, and Masked Visual Actions (MVA)~\citep{draft2}. These methods learn visual dynamics conditioned on robot actions, providing comparisons with data-driven interaction prediction. Their training-data overlap with our evaluation datasets is indicated in Table~\ref{tab:main}. We use their released checkpoints and adapt the action representations and conditioning inputs to our datasets without additional task-specific training.

The second group, \textbf{reconstruction-and-simulation methods}, includes RealWonder~\citep{draft4} and PhysOmni~\citep{physomni}. These methods reconstruct the scene and leverage physical simulation to construct conditions for video generation, providing comparisons with our explicit interaction modeling approach. We adapt their reconstruction and simulation pipelines to our robot manipulation settings. Since the original PhysOmni uses a different video generation backend from our method, we additionally implement a variant using LTX to enable a more controlled comparison under the same generation backend. We also evaluate the original VACE-based variant to examine the effect of different generation backends while keeping the reconstruction and simulation pipeline unchanged. Implementation and adaptation details for each method are provided in the supplementary material.

\paragraph{Implementation details.}
We implement action replay using SAPIEN with PhysX~\citep{draft59,draft61}, with scene construction and simulation performed on an NVIDIA RTX 5090 GPU. For the manipulation-guided assistance in Eq.~(3), we set the position and orientation feedback gains to \(k_p=k_R=100\,\mathrm{s}^{-2}\), and the velocity feedback gains to \(k_d=k_\omega=20\,\mathrm{s}^{-1}\). We cap the norms of the translational and rotational feedback commands at \(25\,\mathrm{m/s^2}\) and \(50\,\mathrm{rad/s^2}\), respectively. The assistance gate is evaluated at 30 Hz using a 30 mm gripper-reference error threshold and a 10 mm capture-distance threshold, with a \(0.10\,\mathrm{s}\) activation ramp.

For video generation, we use frozen pretrained MiniMax H3 and LTX-2.5-22B, with the pretrained Layout-to-Render IC-LoRA for LTX. H3 rendering is performed on an NVIDIA A800 GPU, while LTX generation runs on an NVIDIA RTX 5090 GPU. H3 generates videos at 24 fps with 29 denoising updates, and LTX uses 30 fps with 11 denoising steps. Additional simulator and video-generation configurations are provided in the supplementary material.

\subsection{Results}

\paragraph{Quantitative results.}
Table~\ref{tab:main} shows that our method achieves the best mean and minimum Overall scores across the three datasets, demonstrating stronger cross-dataset generalization and more consistent performance than existing baselines. Among action-conditioned models, performance exhibits strong domain dependence: models perform well on datasets included in their training data but often degrade substantially on unseen datasets. Reconstruction-and-simulation methods avoid this task-specific training dependency, but remain less effective in modeling robot–object interactions. In particular, our method achieves consistently stronger performance in Physics Adherence and Controllability, reflecting the benefits of explicit object-response modeling. These gains reflect the benefits of more accurate scene and object modeling, together with manipulation-guided bounded assistance that compensates for residual physical inaccuracies during simulation, resulting in more reliable interaction references for video generation.

We further examine the influence of video generation backends. Under our framework, MiniMax H3 achieves higher Overall scores than LTX across all three datasets, suggesting that different backends exhibit different strengths in video generation. This backend dependency is also reflected in the comparison between PhysOmni-VACE and PhysOmni-LTX. When using the same LTX backend, our method also achieves higher Overall scores than PhysOmni-LTX, indicating that the performance difference is not solely attributable to the choice of generation backend.

\paragraph{Qualitative results.}

Fig.~\ref{fig:comparison} presents qualitative comparisons on simulated and real-world manipulation tasks. Action-conditioned models exhibit severe failures outside their training domains, including abrupt color changes, distorted scenes, and even the disappearance of the robot arm. Reconstruction-and-simulation methods suffer from inaccurate gripper–object interactions due to reconstruction errors. These errors lead to incorrect object motions in the simulated references and consequently affect the final generated videos. In contrast, our method produces more plausible gripper–object interactions and preserves their relative motion throughout manipulation, consistent with the quantitative improvements in Table~\ref{tab:main}.

\FloatBarrier

\subsection{Ablation Studies}
\begin{table}[!htbp]
\centering
\caption{\textbf{Ablations of condition composition and method components.} Rest denotes the mean of the remaining 13 metrics.}
\label{tab:ablation}
\definecolor{ablationblue}{HTML}{2379CA}
\small
\setlength{\tabcolsep}{2pt}
\renewcommand{\arraystretch}{1.13}
\newcommand{\abscore}[2]{\cellcolor{ablationblue!#1}#2}
\begin{tabularx}{\columnwidth}{@{}l*{3}{>{\centering\arraybackslash}X}}
\toprule
\multirow{2}{*}{Configuration} & Interaction & Instruction & \multirow{2}{*}{Rest $\uparrow$} \\
 & Quality $\uparrow$ & Following $\uparrow$ & \\
\midrule
\textbf{Full method} & \abscore{48}{\textbf{68.22}} & \abscore{48}{\textbf{64.89}} & \abscore{42}{57.52} \\
\midrule
\multicolumn{4}{@{}l}{\textit{Condition composition}} \\
w/o objects & \abscore{22}{64.89} & \abscore{14}{58.67} & \abscore{46}{57.78} \\
w/o object motion & \abscore{10}{58.89} & \abscore{6}{48.00} & \abscore{33}{56.60} \\
\addlinespace[3pt]
\multicolumn{4}{@{}l}{\textit{Component ablations}} \\
w/o assistance & \abscore{27}{66.00} & \abscore{20}{60.89} & \abscore{48}{\textbf{57.88}} \\
w/o orientation constraint & \abscore{37}{67.33} & \abscore{24}{62.22} & \abscore{46}{57.77} \\
w/o stabilization & \abscore{27}{66.00} & \abscore{21}{61.11} & \abscore{47}{57.81} \\
\bottomrule
\end{tabularx}
\end{table}

We evaluate all six configurations using LTX on the same 30 episodes per dataset and average the scores equally across RoboTwin, RoboDojo, and DROID. Among the 15 metrics underlying Table~\ref{tab:main}, we separately report Interaction Quality and Instruction Following, which belong to Physics Adherence and Controllability, respectively, as they most directly reflect robot--object interactions and task execution. 

Rendering only the robot degrades both Interaction Quality and Instruction Following. Keeping objects fixed at their initial poses further degrades performance, suggesting that inconsistent
object motion can be more misleading than the absence of object cues. Jointly rendering robot motion and simulated object responses helps preserve their spatial and temporal relationships during manipulation.

Removing dynamics assistance, the functional orientation constraint, or stabilization consistently degrades both Interaction Quality and Instruction Following. This suggests that inaccuracies in either the initial object configuration or subsequent object dynamics can compromise the interaction cues provided to the video generator. Although the ablated variants achieve slightly higher scores on the remaining metrics, these differences are marginal compared with the improvements in physical interaction and instruction following.

\subsection{Counterfactual Manipulation Evaluation}

We evaluate whether manipulation-guided dynamics assistance preserves the distinction between feasible and infeasible grasps. Since geometric capture does not necessarily guarantee force-bearing contact, bounded assistance alone may still produce invalid grasps.

We construct 20 counterfactual pairs in each of RoboTwin and RoboDojo by varying either the robot motion or the target's initial pose to turn a successful grasp into a failed one in native simulation. To avoid unpredictable results caused by conflicting visual conditions and grasp instructions, we assess grasp outcomes directly from condition videos rather than generated videos. We define the grasp rate as the fraction of condition videos in which the designated target is visibly picked up by the gripper, and the non-grasp rate as the fraction in which it is not. Both rates are computed within each group. As shown in Table~\ref{tab:counterfactual}, the non-grasp rates are 5\% and 100\% for the Graspable and Ungraspable groups, respectively, indicating that our method largely preserves the distinction between feasible and infeasible grasps.

\begin{table}[!htbp]
\centering
\caption{\textbf{Counterfactual grasp evaluation on RoboTwin and RoboDojo.} Graspable and Ungraspable indicate whether the gripper lifts the designated target in native simulation.}
\label{tab:counterfactual}
\small
\begin{tabular}{@{}lcc@{}}
\toprule
Group & Non-grasp rate & Grasp rate \\
\midrule
Graspable & 5\% & 95\% \\
Ungraspable & 100\% & 0\% \\
\bottomrule
\end{tabular}
\end{table}

\FloatBarrier

\section{Conclusion}
We presented ActRehearse, a training-free framework for robot manipulation video generation that jointly models robot motion and the resulting object responses. By combining observation-constrained reconstruction with manipulation-guided dynamics assistance, ActRehearse constructs physically grounded interaction conditions for frozen video generators. Across three datasets and two generation backends, ActRehearse achieves higher mean and minimum Overall scores than all evaluated baselines, demonstrating strong cross-dataset generalization. These results highlight the potential of explicitly modeling robot--object interactions to improve physical plausibility and instruction following without task-specific training.

Despite these improvements, ActRehearse still faces several limitations. Scene reconstruction relies on camera calibration and known robot kinematics and geometry, while occluded geometry and unobserved physical properties remain difficult to recover from a single image. These uncertainties can lead to inaccurate robot--object interactions during simulation. Even with accurate interaction conditions, frozen video generators may fail to faithfully reproduce the simulated motion or maintain temporal consistency across generation windows. Future work will focus on improving reconstruction accuracy under occlusion, modeling physical contacts more faithfully, and enhancing condition adherence over longer sequences.
\section*{LLM Usage Statement}
We used large language models to assist with coding, experiments, and manuscript preparation. Coding agents helped implement ideas and verify experimental results. We also used these tools to check and reformulate equations, edit the prose, and verify bibliography entries against their sources. The authors reviewed all AI-assisted content and take full responsibility for it.
{\small
\bibliographystyle{ieeenat_fullname}
\bibliography{main}
}
\newcommand{\arxivappendix}{}
\clearpage
\providecommand{\suppresolution}[2]{\ensuremath{#1\times#2}}
\setcounter{page}{1}
\renewcommand{\thepage}{S\arabic{page}}
\maketitlesupplementary
\raggedbottom
\setcounter{section}{0}
\renewcommand{\thesection}{S\arabic{section}}
\setcounter{equation}{0}
\renewcommand{\theequation}{S\arabic{equation}}
\renewcommand{\theHsection}{supp.\arabic{section}}
\renewcommand{\theHequation}{supp.\arabic{equation}}
\setcounter{figure}{0}
\renewcommand{\thefigure}{S\arabic{figure}}
\renewcommand{\theHfigure}{supp.\arabic{figure}}
\setcounter{table}{0}
\renewcommand{\thetable}{S\arabic{table}}
\renewcommand{\theHtable}{supp.\arabic{table}}

\section{Scene Geometry and Coordinate Conventions}
\label{sec:reconstruction}

This section details the geometric quantities used for scene fitting and initialization. We first establish metric depth and support geometry, then distinguish source-mesh coordinates from simulation body coordinates, and finally describe the evidence-based orientation constraints.
Throughout the supplement, \(T_{AB}\) maps coordinates from
frame \(B\) to frame \(A\). The subscripts \(W,G,O,C\)
denote the world, gripper, object, and camera frames,
respectively, with the world \(Z\)-axis pointing upward.
The source-mesh and simulation body frames are distinguished
below. Unprefixed equation numbers refer to the main paper.

\subsection{Support-Plane Estimation and Depth Calibration}

\paragraph{Metric scale references.}
Configured table-height priors or calibrated stereo observations
provide metric scale. Camera calibration maps observations to
the robot's world frame; DA3 predictions alone do not establish
metric scale.

\paragraph{Support-plane representation.}
We represent the tabletop by a world-frame plane
\(\pi=(\mathbf n,d)\):
\[
\mathbf n^\top\mathbf X_W+d=0,
\]
where \(\mathbf X_W=[X,Y,Z]^\top\) is a point on the plane,
\(\|\mathbf n\|_2=1\), and \(n_z>0\).
World coordinates and the plane offset \(d\) are measured in
metres. For a known horizontal table height \(h\), we use
\(\mathbf n=(0,0,1)^\top\) and \(d=-h\).

When calibrated stereo observations are available, we recover
metric depth from disparity and back-project reliable pixels
into world coordinates. We use RANSAC to fit a plane to the
back-projected points within candidate tabletop regions.
We evaluate the fit using residuals on spatially held-out
points and the spatial coverage of the observations.
For a tilted tabletop, we retain its normal and offset.
Its world \(Z\) coordinate at horizontal position \((X,Y)\) is
\begin{equation}
\label{eq:supp-mr1}
h(X,Y)=-\frac{n_xX+n_yY+d}{n_z}.
\end{equation}
This height is expressed in the robot's world frame and does
not necessarily denote height above the floor. We use the observed or configured tabletop extent to
delimit the region available for object support.

\paragraph{Plane-induced depth reference.}
We use the camera intrinsics \(K\) and camera-to-world
transform \(T_{WC}\) from Eq.~(4) of the main paper.
Let \(R_{WC}\) and \(\mathbf p_{WC}\) denote its rotation and
translation. For pixel coordinates \((u,v)\) in the image
domain associated with \(K\), define
\(\tilde{\mathbf u}=[u,v,1]^\top\).
A point along the corresponding camera ray is
\[
\mathbf X_W(D)
=
\mathbf p_{WC}
+
D R_{WC}K^{-1}\tilde{\mathbf u}.
\]
Under the standard pinhole convention in which
\(K^{-1}\tilde{\mathbf u}\) has third coordinate one,
\(D\) is camera-axis depth rather than Euclidean distance
from the camera centre. Intersecting this ray with the
support plane gives
\begin{equation}
\label{eq:supp-mr2}
D_\pi(u,v)
=
-\frac{\mathbf n^\top\mathbf p_{WC}+d}
{\mathbf n^\top R_{WC}K^{-1}\tilde{\mathbf u}}.
\end{equation}
We discard rays nearly parallel to the plane, intersections
behind the camera, and depths outside the valid range.

\paragraph{Depth calibration and fusion.}
After excluding identified foreground regions, we robustly
fit an affine calibration to valid tabletop pixels:
\begin{equation}
\label{eq:supp-mr3}
D_{\mathrm{cal}}(u,v)
=
a_D D_{\mathrm{DA3}}(u,v)+b_D,
\qquad a_D>0.
\end{equation}
Here, \(D_{\mathrm{DA3}}\) is the Depth Anything~3
prediction~\citep{draft56}, and \(D_{\mathrm{cal}}\) is
camera-axis depth in metres. The scale coefficient \(a_D\)
converts the prediction to metric depth, and the offset
\(b_D\) is measured in metres. We estimate both coefficients
against the plane-induced reference \(D_\pi\).

The visible-depth reference \(D_{\mathrm{ref}}\) uses
calibrated DA3 predictions, with reliable stereo depth taking
precedence where available. Within stereo-supported tabletop
interiors, we replace local values with fitted plane depths
consistent with the stereo observations. We record the source
of every depth value. We use \(D_{\mathrm{ref}}\) for object
localization and visible-surface fitting, while the support
plane and its valid extent constrain placement and
initialization.

\paragraph{Geometric inputs by dataset.}
For RoboTwin~\citep{robotwin2}, the official environment
configuration provides table height. Clean scenes use a base
height of \(0.74\,\mathrm m\) plus the task-specific offset;
for randomized scenes, we recover the table height from the
configuration and episode seed.

For RoboDojo~\citep{robodojo}, we use a configured tabletop
prior of \(0.765\,\mathrm m\). This value is a scene prior,
not a per-episode measurement.

For DROID~\citep{droid}, we recover depth from synchronized
ZED left and right images at the initial observation time,
using calibrated intrinsics and the stereo baseline in
metres. The DROID-3D camera extrinsics from
DepthWorld~\citep{depthworld} place these observations in
world coordinates for support-plane estimation.
ActRehearse uses this stereo depth on DROID.

\subsection{Source-Mesh and Simulation Body Frames}

In the similarity transform in Sec.~\ref{sec:method_scene}, \(i\) indexes objects,
\(\mathbf x_O\) is a point in source-mesh coordinates,
and \(\mathbf x_W\) is its fitted world position.
The parameters \(s_i>0\), \(R_i\in SO(3)\), and
\(\mathbf t_i\) denote the uniform scale, rotation,
and translation, respectively.
Here, \(SO(3)\) is the group of three-dimensional rotations.
The functional axis \(\mathbf a_i\) is expressed in
source-mesh coordinates.
During asset construction, we incorporate the fitted scale
and express the geometry in a fixed simulation body frame.
Object poses, the local centre of mass, and body-frame inertial
properties in Eqs.~(2)--(3) refer to this simulation body frame.
Thus, the fitting rotation \(R_i\) and simulated body rotation
\(R\) act on different local coordinates and cannot be
interchanged. During replay, the mesh shape and scale remain fixed
as the body pose evolves. For the functional axis, let \(R_0\) denote the rotation
from simulation body coordinates to world coordinates
at the fitted placement. The corresponding body-frame
axis is
\[
\mathbf a_{i,B}=R_0^\top R_i\mathbf a_i.
\]
This axis remains fixed relative to the body after asset
construction. For a current body rotation \(R\) during
initialization, its world-space direction is
\(R\mathbf a_{i,B}\). The direction-cone test in
Sec.~\ref{sec:functional-surface-orientation} can therefore
be equivalently written as
\[
(R\mathbf a_{i,B})^\top\mathbf d_i
\geq \cos 25^\circ.
\]

\subsection{Functional-Surface Orientation Constraints}
\label{sec:functional-surface-orientation}

\paragraph{Evidence requirements.}
We apply the orientation constraint only when Qwen clearly identifies an
opening or exterior base, the initial image confirms direct tabletop
support, and the inferred opening direction is consistent with both the mesh geometry and the observed depth. Visible inner walls
or an interior floor count as opening evidence.

\paragraph{Mesh opening axis.}
We cast rays inward from both ends of the mesh coordinate axes and
vertex principal-component axes. At each end, we sample a perpendicular
cross-section using a central disk and an outer annulus
(Table~\ref{tab:orientation-sampling}). Let \(\mathcal D_c\) and
\(\mathcal D_r\) contain their finite first-hit distances, respectively,
and let \(L\) be the difference between the 99th and 1st percentiles of
vertex coordinates along the axis. With rim distance
\(d_{\mathrm{rim}}=P_{25}(\mathcal D_r)\), where \(P_p\) denotes the
\(p\)-th percentile, the opening score is
\begin{equation}
\label{eq:supp-opening-score}
\chi =
\max\!\left(0,
  \frac{\operatorname{median}(\mathcal D_c)-d_{\mathrm{rim}}}{L}
\right) r_{\mathrm{deep}}.
\end{equation}
Here, \(r_{\mathrm{deep}}\) is the fraction of finite central hits deeper
than \(d_{\mathrm{rim}}+0.10L\). Directions receive zero score if finite-hit
coverage falls below \(85\%\) for central rays or \(60\%\) for annular rays.
We accept the highest-scoring direction only if \(\chi\ge0.12\),
\(r_{\mathrm{deep}}\ge0.65\), and it has a score margin of at least
\(0.08\) over competing directions whose dot product with it is below \(0.90\).

Under the main paper's convention, \(\mathbf a_i\) is the unit axis
pointing outward through the opening in the source-mesh frame. When
probing an already placed mesh, we obtain a world-space axis
\(\mathbf a_{i,W}\) and test \(\Delta R_i\mathbf a_{i,W}\), where
\(\Delta R_i\) rotates the current mesh to the candidate orientation.
Probing identifies opening evidence in the generated mesh. Occluded
geometry in the real object remains unverified.

\paragraph{Depth verification and direction cone.}
Distances to the mask boundary define the central region and peripheral
band using the sampling ranges in Table~\ref{tab:orientation-sampling}.
Before outlier trimming, valid depth must cover at least \(70\%\) of the
mask and contain at least \(40\) pixels, with at least \(20\) valid
peripheral points and \(10\) valid central points. We fit a plane to the
peripheral 3D points reconstructed using \(D_{\mathrm{ref}}\), remove
points with large residuals, and refit the plane.

Let \(\mathcal P_B\) and \(\mathcal P_C\) denote the retained peripheral
and valid central points in world coordinates, and let \(\mathbf b\) be
the coordinate-wise median of \(\mathcal P_B\). With world \(+Z\) pointing
upward, we choose the sign of the fitted unit normal \(\mathbf n^\uparrow\)
so that its \(Z\) component is nonnegative. We compute
\begin{equation}
\label{eq:supp-depth-recession}
\begin{aligned}
\sigma &= 1.4826\operatorname{median}_{\mathbf P\in\mathcal P_B}
  \left|(\mathbf P-\mathbf b)^\top\mathbf n^\uparrow\right|,\\
\delta &= -\operatorname{median}_{\mathbf P\in\mathcal P_C}
  \left[(\mathbf P-\mathbf b)^\top\mathbf n^\uparrow\right].
\end{aligned}
\end{equation}
The residual scale \(\sigma\) and signed central recession \(\delta\) are
measured in metres. In addition to the coverage and point-count
requirements, depth must satisfy \(\sigma\le0.008\,\mathrm{m}\) or
\(|\delta|>\max(0.003\,\mathrm{m},4\sigma)\).
Let \(\epsilon=\max(0.003\,\mathrm{m},3\sigma)\). We choose the
camera-facing normal
\(\mathbf n^{\mathrm{vis}}\in\{\mathbf n^\uparrow,-\mathbf n^\uparrow\}\)
such that \((\mathbf n^{\mathrm{vis}})^\top(\mathbf p_{WC}-\mathbf b)\ge0\),
where \(\mathbf p_{WC}\) is the camera origin in world coordinates.
A visible opening with \(\delta>\epsilon\) gives target direction
\(\mathbf d_i=\mathbf n^{\mathrm{vis}}\). A visible exterior base with
\(|\delta|\le\epsilon\) gives \(\mathbf d_i=-\mathbf n^{\mathrm{vis}}\).
Other cases receive no constraint.

The cone \(\Omega_i\) contains unit directions within \(25^\circ\) of
\(\mathbf d_i\). We accept a candidate rotation \(R_i\) only if
\((R_i\mathbf a_i)^\top\mathbf d_i\geq\cos 25^\circ\).
The observed direction \(\mathbf d_i\) remains fixed during fitting.
Alongside the geometric fitting checks, we test settling proposals before
and after refitting to the initial image. We repeat the angular test after scene
loading, after pre-stabilization, and at replay start. We reject
initializations that violate an established cone. Objects with
insufficient evidence retain an unverified orientation. The cone applies
only to fitting and initialization. The object can rotate outside the
cone during subsequent manipulation.

\begin{table}[tbp]
\centering\footnotesize
\caption{\textbf{Sampling regions and plane-fitting settings for
functional-surface orientation.}}
\label{tab:orientation-sampling}
\setlength{\tabcolsep}{3pt}
\renewcommand{\arraystretch}{1.1}
\begin{tabularx}{\linewidth}
{@{}>{\raggedright\arraybackslash}p{0.24\linewidth}>{\raggedright\arraybackslash}X@{}}
\toprule
Item & Setting \\
\midrule
Mesh ray sampling
& Use a \(41\times41\) elliptical grid per end. The normalized radius is
\(<0.40\) for the central disk and ranges from \(0.80\) to \(0.98\) for
the annulus. \\
\addlinespace[2pt]
Image depth regions
& Compute percentiles over mask-interior distances to the boundary.
Central pixels are at or above the 65th percentile. The peripheral band
runs from the larger of \(1\,\mathrm{px}\) and the 12th percentile to
the 35th percentile. \\
\addlinespace[2pt]
Plane fitting
& Use at most three trimming rounds. Retain points whose absolute
residual is at most the larger of \(1\,\mathrm{mm}\) and the 75th
percentile of absolute residuals. Each round requires at least \(12\)
retained points. \\
\bottomrule
\end{tabularx}
\end{table}

\subsection{Geometric Fitting and Stable Initialization}
\label{sec:fitting-initialization}

\paragraph{Geometric fitting.} For each mesh, we refine up to three initial poses using the observed silhouette and, when reliable, calibrated depth. We first optimize uniform scale and translation, then jointly refine both with rotation using Powell's method. For objects with confirmed direct tabletop support, the support plane determines the vertical position. The local objective is

\[
\begin{aligned}
\mathcal L_{\mathrm{fit}}
 &= 1-\operatorname{IoU}(M,\widehat M)+0.1 E_b \\
 &\quad + w_d E_d + 0.01\lVert\mathbf h\rVert_2^2,\\
E_d &= \frac{1}{|\mathcal V|}\sum_{p\in\mathcal V}
 \min\!\left(\frac{|\widehat D(p)-D_{\mathrm{ref}}(p)|}{\tau_d},1\right).
\end{aligned}
\]
Here, $M$ and $\widehat M$ are the observed and rendered visible masks. $E_b$ is the mean distance from rendered boundary pixels to the nearest observed boundary, normalized by $10$ pixels. We compare rendered depth $\widehat D$ with calibrated depth $D_{\mathrm{ref}}$ over reliable interior pixels $\mathcal V$ covered by the rendered object, with $\tau_d=30$~mm. The update $\mathbf h$ contains a rotation vector in radians, translation in meters, and the log scale multiplier.

We set $w_d=0.7$ on RoboTwin and RoboDojo. On DROID, we set $w_d=0.05$ for objects that pass the depth reliability check and omit the depth term otherwise. We retain the lowest-loss local fit. Where applicable, we check candidate orientations against the cone in Sec.~\ref{sec:functional-surface-orientation} and assess any increase in depth error.

\begin{table}[!htbp]
\centering\small
\caption{\textbf{Additional fitting and initialization settings.} Search bounds are relative to the input of each refinement stage.}
\label{tab:fit-init}
\begin{tabularx}{\linewidth}{@{}l>{\raggedright\arraybackslash}X@{}}
\toprule
Quantity & Setting \\
\midrule
Scale multiplier & $[0.8,1.2]$ for fitting and refitting \\
Translation & Initially $\pm30$~mm per free axis \\
Rotation vector & Per component, $\pm5^\circ$ initially and $\pm15^\circ$ for optional repair on RoboTwin and RoboDojo, $\pm15^\circ$ on DROID \\
\midrule
Terminal speeds & At most $2$~mm/s and $0.02$~rad/s \\
Tabletop contact & At least $80\%$ of the final $0.5$~s \\
Refit boundary & Median distance $\leq1$ pixel and 95th percentile $\leq2$ pixels \\
Collision pad & Height $\leq6$~mm. Width $\leq30$~mm and $\leq40\%$ of the smaller horizontal object dimension \\
\bottomrule
\end{tabularx}
\end{table}

\paragraph{Stable initialization.} We test each dynamic object with confirmed direct tabletop support in isolation for $2$~s under gravity and contact, with dynamics assistance disabled. We track drift throughout the test because an object can tip over and still come to rest. We require the center of mass to stay within $1$~mm of its starting position and the orientation within $0.5^\circ$ of its initial value. We also check terminal speeds and sustained tabletop contact (Table~\ref{tab:fit-init}). Stable objects retain their fitted poses.

If an unstable object settles within $30$~mm of its fitted position, we consider its settled orientation for refitting. We allow rotations up to $20^\circ$ with functional-orientation evidence and $5^\circ$ otherwise.

Since settling can displace the object from its observed location, we fix the proposed orientation and refit its position and uniform scale to the initial image $I_0$. We require a mask IoU of at least $0.90$, check boundary alignment, and enforce any established orientation constraint. We use depth only to assess the refit. The median absolute depth residual may increase by at most $2$~mm relative to the original fit, with both medians computed over the same valid foreground pixels. We retest the remaining candidates and accept only stable refits.

If pose correction fails, we may attach a small, non-rendered collision pad beneath the object. The pad moves with the body, adds no mass and collides only with the tabletop. Finally, we check projection agreement, pose drift, and penetration in the assembled scene. Replay begins from the resulting static scene $S_0$ without resetting object poses.

\section{Manipulation-Guided Dynamics Assistance}
\label{sec:assistance}

This section details the object association and
auxiliary-control calculations used to implement
main-paper Eqs.~(2)--(3) in SAPIEN with
PhysX~\citep{draft59,draft61}.

\subsection{Object Selection and Assistance Timing}

\paragraph{Manipulation intervals.}
Let \(g_k\) be the input gripper control reference at action
sample \(k\), and let \(\tilde g_k\in[0,1]\) be its converted
opening, with larger values indicating a more open gripper.
The sequence
\(\tilde g=\{\tilde g_k\}_{k=1}^{N_A}\)
contains \(N_A\) action samples.
We extract closure-to-reopening intervals using separate
closure and reopening thresholds, which prevent repeated
transitions near a single threshold.

The operator \(P_p\) denotes the \(p\)-th percentile, and
\(\Delta t_{\mathrm{record}}\) is the median interval between
successive action timestamps. Table~\ref{tab:assist-selection}
lists the event and association parameters.
If reopening is not observed, the recording endpoint bounds
the interval; this endpoint is not labeled as an observed
release.

\begin{table*}[t]
\centering\small
\caption{\textbf{Event extraction and object selection.}
Distances are evaluated using the current simulated state
unless otherwise specified.}
\label{tab:assist-selection}
\begin{tabularx}{\linewidth}
{@{}p{0.30\linewidth}>{\raggedright\arraybackslash}X@{}}
\toprule
Item & Definition or value \\
\midrule
Opening range
&
\(g_l=P_2(\tilde g),\
g_h=P_{95}(\tilde g),\
\Delta g=g_h-g_l\);
no events are extracted if \(\Delta g<0.08\)
\\
Closure / reopening thresholds
&
\(g_l+0.30\Delta g\) /
\(g_l+0.75\Delta g\)
\\
Minimum interval duration
&
\(\max(0.06\,\mathrm{s},
1.5\Delta t_{\mathrm{record}})\)
\\
Association rate
&
\(30\,\mathrm{Hz}\)
\\
Maximum actual-to-reference gripper-origin distance
&
\(30\,\mathrm{mm}\)
\\
Maximum capture distance to the inter-finger volume
&
\(10\,\mathrm{mm}\)
\\
Finger-contact evidence
&
Minimum contact-pair separation \(\leq0\);
or separation \(\leq0.5\,\mathrm{mm}\) with summed
contact-impulse magnitudes
\(>10^{-9}\,\mathrm{N\,s}\)
\\
Candidate ambiguity
&
The top two candidates have the same contact status and
a distance difference \(<3\,\mathrm{mm}\)
\\
Initial-mask disambiguation
&
The preferred candidate has \(\gamma_i\geq0.15\)
and exceeds the runner-up by at least \(0.10\);
ambiguity is not resolved without mask evidence
\\
First-approach projection region
&
Convex hull of projected inter-finger volumes in the
\(0.3\,\mathrm{s}\) before first closure;
volume boundaries are expanded by \(5\,\mathrm{mm}\)
along each axis before projection
\\
\bottomrule
\end{tabularx}
\end{table*}

\paragraph{Runtime geometric selection.}
Within each interval, we attempt to associate each arm with
an object. The distance between the actual and reference
gripper-frame origins must satisfy the threshold in
Table~\ref{tab:assist-selection}.

We transform the bounding boxes of the two finger collision
geometries into the actual gripper frame. Their inner-face
gap along the closing axis and overlapping extents along
the other axes define an approximate inter-finger volume.
For object \(i\), \(d_i\) is the minimum distance from its
sampled surface points to this volume.

Candidates with finger-contact evidence take priority;
candidates with the same contact status are ranked by
increasing \(d_i\). The selected candidate must satisfy the
capture-distance threshold even when contact evidence is
present.

\paragraph{Initial-image disambiguation.}
If the two leading candidates have the same contact
status and similar distances, we use their initial-image
masks to determine whether to accept the top-ranked candidate. Define
\[
\gamma_i
=
\frac{|M_i\cap U|}{\max(1,|U|)},
\]
where \(M_i\) is the set of object-mask pixels and \(U\)
contains the pixels covered by the convex hull of projected
inter-finger volumes before the first closure.
The operators \(\cap\) and \(|\cdot|\) denote set intersection
and pixel count. Thus, \(\gamma_i\) is the fraction of the projected
approach region covered by the initial mask of object \(i\).

Table~\ref{tab:assist-selection} specifies the projection
interval and disambiguation thresholds. Mask evidence is
used only during each arm's first approach. Later events
rely on current simulated states because an initial mask
need not describe the object's current location.
If ambiguity remains, association is deferred until
subsequent states resolve it.

\paragraph{Activation and association.}
Assistance can begin before contact when an object is near
the inter-finger region. We log contact-supported and
proximity-based activations separately. Each arm can be associated
with at most one object at a time, while multiple arms can
be associated with the same object.

\subsection{Target Poses and Velocities}

The variable \(t\) denotes simulation time.
The superscript \(\mathrm{ref}\) denotes a robot reference,
while a star denotes an object target used by the
auxiliary controller.
We interpolate joint references \(q_k\) between action
timestamps \(t_k\) and apply forward kinematics to obtain the
reference gripper pose \(T_{WG}^{\mathrm{ref}}(t)\).
Finite differences of its translation and rotation give the
reference gripper-origin linear velocity
\(\mathbf v_G^{\mathrm{ref}}\) and gripper angular velocity
\(\boldsymbol\omega_G^{\mathrm{ref}}\), both expressed in
world coordinates.

The relative transform \(T_{GO}\) recorded at activation time
\(t_a\) remains fixed while the association is active.
Main-paper Eq.~(2) defines this transform and the target pose
\(T_{WO}^{*}(t)\). The target and actual poses coincide at
activation, although their velocities may differ. The target
does not create a rigid attachment in the simulator.

Let \((R,\mathbf p)\) and \((R^{*},\mathbf p^{*})\) denote
the actual and target body poses. Both \(R\) and \(R^{*}\)
map simulation body coordinates to world coordinates.
For the local centre-of-mass (COM) position \(\mathbf c_O\),
the actual COM position is
\[
\mathbf x=\mathbf p+R\mathbf c_O.
\]
Writing \(\mathbf p_G^{\mathrm{ref}}\) for the reference
gripper-origin position, the target COM position and
velocities are
\begin{equation}
\label{eq:supp-mg2}
\begin{aligned}
\mathbf x^{*}
&=
R^{*}\mathbf c_O+\mathbf p^{*},\\
\mathbf v^{*}
&=
\mathbf v_G^{\mathrm{ref}}
+
\boldsymbol\omega_G^{\mathrm{ref}}
\times
\left(\mathbf x^{*}-\mathbf p_G^{\mathrm{ref}}\right),\\
\boldsymbol\omega^{*}
&=
\boldsymbol\omega_G^{\mathrm{ref}}.
\end{aligned}
\end{equation}
The cross product accounts for target COM motion induced by
gripper rotation. Its lever arm runs from the reference
gripper origin to the target COM, regardless of whether the
body-frame origin coincides with the COM.
Main-paper Eq.~(2) and Eq.~\eqref{eq:supp-mg2} use only
the robot reference and the object state at activation.

\subsection{Bounded Control and Multi-Arm Aggregation}

We use the translational and rotational controls
\(\mathbf u_x,\mathbf u_R\) in main-paper Eq.~(3).
The actual COM linear velocity \(\mathbf v\), angular velocity
\(\boldsymbol\omega\), and corresponding velocity errors are
expressed in world coordinates.

The controls \(\mathbf u_x\) and \(\mathbf u_R\) have units
of linear and angular acceleration, respectively.
The gains \(k_p,k_R\) have units of \(\mathrm{s}^{-2}\),
and \(k_d,k_\omega\) have units of \(\mathrm{s}^{-1}\).
The gravitational acceleration \(\mathbf g\) is distinct
from the gripper control reference \(g_k\).

The matrix logarithm \(\operatorname{Log}\) maps
\(R^{*}R^\top\) to a skew-symmetric matrix, and the
vee operator converts this matrix to a rotation-error
vector expressed in world coordinates.

\paragraph{Object-level input bounds.}
For a nonzero vector \(\mathbf u\) and threshold \(c>0\),
define
\[
\operatorname{sat}_c(\mathbf u)
=
\mathbf u\min\left(1,\frac{c}{\|\mathbf u\|_2}\right),
\qquad
\operatorname{sat}_c(\mathbf 0)=\mathbf 0.
\]
The thresholds \(a_{\max}\) and \(\beta_{\max}\) bound the
norms of the translational and rotational controls.
The auxiliary force and torque are defined by main-paper
Eq.~(3), both in world coordinates. Here, \(m\) is the
simulated body mass, and \(\eta=\eta(t)\in[0,1]\) is the
activation coefficient defined in Sec.~\ref{sec:assist-stop}.

The tensor \(I_W\) is the inertia about the COM expressed
in world coordinates. Let
\(J=\operatorname{diag}(J_1,J_2,J_3)\) contain the principal
moments of inertia, and let \(Q\in SO(3)\) map principal
inertia coordinates to simulation body coordinates. Then
\[
I_W=RQJQ^\top R^\top,
\]
where \(R\) is the current body rotation, not the source-mesh
fitting rotation \(R_i\).

The auxiliary force and torque satisfy
\begin{equation}
\label{eq:supp-mg5}
\begin{aligned}
\|\mathbf f_{\mathrm{aux}}\|_2
&\leq
\eta m a_{\max},\\
\|\boldsymbol\tau_{\mathrm{aux}}\|_2
&\leq
\eta\lambda_{\max}(I_W)\beta_{\max},
\end{aligned}
\end{equation}
where \(\lambda_{\max}(I_W)\) is the largest eigenvalue of
the inertia tensor. These bounds constrain the auxiliary force and torque.
They do not bound the object's total linear or angular
acceleration.

Gravity compensation is included before saturation and
activation weighting.

The simulator integrates the auxiliary force applied at the
COM and the auxiliary torque together with gravity and
contact effects. Assistance does not directly overwrite
object poses or velocities.

\paragraph{Multiple associated arms.}
For an object associated with multiple arms, let
\(\mathcal H\) be the set of associated arms.
Each arm \(a\) computes unsaturated controls
\(\mathbf u_{x,a},\mathbf u_{R,a}\) and an activation
coefficient \(\eta_a\).
When \(\sum_{a\in\mathcal H}\eta_a>0\), we define
\begin{equation}
\label{eq:supp-mg6}
\begin{aligned}
w_a
&=
\frac{\eta_a}
{\sum_{b\in\mathcal H}\eta_b},\\
\bar{\mathbf u}_x
&=
\sum_{a\in\mathcal H}w_a\mathbf u_{x,a},\\
\bar{\mathbf u}_R
&=
\sum_{a\in\mathcal H}w_a\mathbf u_{R,a},\\
\eta_{\mathrm{obj}}
&=
\max_{a\in\mathcal H}\eta_a.
\end{aligned}
\end{equation}
We replace
\((\mathbf u_x,\mathbf u_R,\eta)\)
in the force and torque expressions of main-paper Eq.~(3) with
\((\bar{\mathbf u}_x,\bar{\mathbf u}_R,\eta_{\mathrm{obj}})\)
and apply saturation once per object.

The normalized average avoids repeated gravity compensation,
and object-level saturation preserves the bounds in
Eq.~\eqref{eq:supp-mg5} with
\(\eta=\eta_{\mathrm{obj}}\).
We apply no assistance when all activation coefficients
are zero.

\begin{table}[!b]
\centering\small
\caption{\textbf{Control and termination parameters.}}
\label{tab:assist-control}
\begin{tabularx}{\linewidth}
{@{}>{\raggedright\arraybackslash}p{0.43\linewidth}
>{\raggedright\arraybackslash}X@{}}
\toprule
Parameter & Value \\
\midrule
Translational gains \(k_p,k_d\)
&
\(100\,\mathrm{s}^{-2},20\,\mathrm{s}^{-1}\)
\\
Rotational gains \(k_R,k_\omega\)
&
\(100\,\mathrm{s}^{-2},20\,\mathrm{s}^{-1}\)
\\
\(a_{\max},\beta_{\max}\)
&
\(25\,\mathrm{m/s^2},50\,\mathrm{rad/s^2}\)
\\
\(\tau_{\mathrm{on}},\tau_{\mathrm{off}}\)
&
\(0.10\,\mathrm{s},(2/30)\,\mathrm{s}\)
\\
Persistent position-error termination
&
COM error \(>80\,\mathrm{mm}\) continuously for
at least \(0.10\,\mathrm{s}\)
\\
Persistent penetration termination
&
Penetration at contacts involving the object
\(>8\,\mathrm{mm}\) continuously for at least
\(0.05\,\mathrm{s}\)
\\
Multi-arm target conflict
&
Maximum pairwise target COM distance
\(>40\,\mathrm{mm}\)
\\
\bottomrule
\end{tabularx}
\end{table}

\begin{table*}[!t]
\centering\small
\caption{\textbf{Initial image and condition video resolutions.}
The first-frame file size can differ from the source
observation size. The LTX conditioning canvas also sets
its RGB output resolution.}
\label{tab:resolutions}
\begin{tabularx}{\linewidth}
{@{}>{\raggedright\arraybackslash}Xcccc@{}}
\toprule
Dataset
&
\shortstack{LTX\\first-frame file}
&
\shortstack{LTX\\stored render}
&
\shortstack{LTX\\canvas and output}
&
\shortstack{Local H3\\reference canvas}
\\
\midrule
RoboTwin
&
\suppresolution{640}{480}
&
\suppresolution{640}{480}
&
\suppresolution{1280}{960}
&
\suppresolution{640}{480}
\\
RoboDojo
&
\suppresolution{640}{480}
&
\suppresolution{640}{480}
&
\suppresolution{1280}{960}
&
\suppresolution{640}{480}
\\
DROID
&
\suppresolution{1280}{720}
&
\suppresolution{1280}{720}
&
\suppresolution{1024}{576}
&
\suppresolution{640}{384}
\\
\bottomrule
\end{tabularx}
\end{table*}

\begin{table*}[!t]
\centering\small
\caption{\textbf{Model components for ActRehearse-LTX
inference.}}
\label{tab:ltx-weights}
\begin{tabularx}{\linewidth}
{@{}p{0.25\linewidth}>{\raggedright\arraybackslash}X@{}}
\toprule
Component & Checkpoint file \\
\midrule
Distilled transformer
&
\path{ltx-2.5-22b-distilled-transformer-bf16.safetensors}
\\
Text encoder
&
\path{gemma4-12b-with-proj-ltx-2.5-bf16.safetensors}
\\
Video VAE
&
\path{ltx-2.5-video-vae-bf16.safetensors}
\\
Audio VAE
&
\path{ltx-2.5-audio-vae-bf16.safetensors}
\\
\(2\times\) spatial upsampler
&
\path{ltx-2.5-latent-spatial-upscaler-x2-bf16-1.0.safetensors}
\\
Layout-To-Render IC-LoRA
&
\path{ltx-2.5-22b-ic-lora-layout-to-render-1.0.safetensors}
\\
\bottomrule
\end{tabularx}
\end{table*}

\subsection{Activation, Release, and Termination}
\label{sec:assist-stop}

For a dimensionless scalar \(\zeta\), define
\[
h_{\mathrm{ramp}}(\zeta)=r^2(3-2r),
\]
\[
r=\operatorname{clip}(\zeta,0,1)
=\min(1,\max(0,\zeta)).
\]
The positive durations \(\tau_{\mathrm{on}}\) and
\(\tau_{\mathrm{off}}\), measured in seconds, control the
ramp-up and ramp-down of assistance.

Let \(t_o\) be the observed reopening time, or the recording
endpoint if reopening is not observed.
In the absence of early termination, each association uses
\begin{equation}
\label{eq:supp-mg7}
\eta(t)
=
h_{\mathrm{ramp}}\!\left(
\frac{t-t_a}{\tau_{\mathrm{on}}}
\right)
\left[
1-
h_{\mathrm{ramp}}\!\left(
\frac{t-t_o}{\tau_{\mathrm{off}}}
\right)
\right].
\end{equation}
Assistance ramps up after activation. If simulation
continues beyond \(t_o\), it ramps down according to
Eq.~\eqref{eq:supp-mg7}.

The object retains its simulated linear and angular
velocities when assistance ends. Neither velocity is set
to zero or replaced by its reference value.

\paragraph{Early termination.}
We disable an arm's assistance when the associated object's
COM position error or penetration depth exceeds the
corresponding threshold continuously for the duration in
Table~\ref{tab:assist-control}. Each timer resets when its
threshold is no longer exceeded.

If the maximum pairwise separation between target COM
positions exceeds the multi-arm threshold, we disable all
assistance to that object. These terminations bypass the
release ramp. A terminated association cannot reactivate
within the same event.

\section{Reference Rendering and Video Generation}
\label{sec:generation}

\subsection{Condition Video Rendering}

In Eq.~(4), \(\mathcal R\) denotes the renderer,
and \(S_{\mathrm{robot}}(t_j)\) and
\(S_{\mathrm{objects}}(t_j)\) are the actual simulated
robot and object states at rendering time \(t_j\),
including the effects of assistance.
The index \(j\) identifies a rendered frame \(C_j\),
and \(C=\{C_j\}_{j=1}^{N}\) is the condition video of \(N\) frames. The video generator \(G_\theta\), with fixed parameters \(\theta\), produces the video \(\widehat V\). Action and rendering samples share a physical timeline but need not occur at identical times.

Table~\ref{tab:resolutions} lists the resolutions of the first-frame image files, stored reference renders, and inference canvases. For LTX, the condition video is resized while preserving its aspect ratio, and the appearance image is encoded separately. RoboTwin's appearance file is obtained by upscaling the \(\suppresolution{320}{240}\) source observation. For DROID, a \(2\times\) latent upsampler expands the first-stage grid from \(\suppresolution{512}{288}\) to \(\suppresolution{1024}{576}\). Local H3 inference pads the resized DROID reference to \(\suppresolution{640}{384}\).

\subsection{LTX-2.5}

We use distilled LTX-2.5-22B~\citep{ltx25} with the frozen
Layout-To-Render IC-LoRA~\citep{draft62} and seed 1414.
Table~\ref{tab:ltx-weights} lists the checkpoint files.
The first RGB observation conditions the first frame of
the full sequence. Image, layout, and video conditioning
strengths are all 1.0, and the IC-LoRA is used in both
generation stages.

The reference is processed at 30~fps.
We repeat its final frame as needed to pad the sequence
to a length of \(8n+1\), where \(n\) is a nonnegative integer.
Full windows contain 177 frames and overlap by 17 frames,
giving a stride of 160 frames.
Each full window corresponds to 23 latent time positions,
with three latent positions shared between adjacent
windows.

Each window uses eight denoising steps, spatial latent
upsampling, and three further denoising steps.
For subsequent windows, each stage reuses the preceding
window's latent tail at strength 1.0.
We retain the earlier window's RGB frames in the overlap
and trim the padded suffix from the final sequence.

\subsection{MiniMax H3}

Local MiniMax~H3~\citep{draft60} inference uses Ref2VA. For an input reference with \(N\) frames at \(f\) fps, the implementation resamples it to \(\lceil 24N/f\rceil\) frames at 24~fps. Windows contain up to 328 frames, overlap by 17 frames, and advance by 311 frames. All calls share the appearance image, instruction, and seed 310, with 30 schedule points corresponding to 29 updates. Each window is padded to a supported length of \(5+17n\), where \(n\) is a nonnegative integer. After generation, we remove padding and discard the first 17 frames of each later window. Because windows are generated independently, object pose or appearance may change at window boundaries.

\subsection{Generation Prompt}
\label{sec:generation-prompt}
MiniMax~H3 and LTX-2.5 use the following prompt with the first frame and the rendered condition video segment. We replace the bracketed text with the episode's task instruction.

\begin{quote}
\small\raggedright
\font\promptbrackets=gbsnu30 at 9pt
\texttt{<Picture~1>} is the appearance reference. \texttt{<Video~1>} is the robot-and-object motion reference. Task: {\promptbrackets\char"10}task instruction{\promptbrackets\char"11}\\
Follow the complete supplied reference segment in order with a fixed camera.
Preserve the real robot, rigid gripper, object identities, texture, table and lighting from the image.
Objects stay fixed before contact and move with the gripper only after grasping.
Keep fingers rigid, touching the object exterior without penetration.
Do not add people, hands, objects, repeated motions, gray proxy materials or actions after the reference ends.
\end{quote}

\section{Datasets and Baseline Implementations}
\label{sec:baselines}
\subsection{Episode Selection}\label{sec:datasets}

\par\noindent\begin{minipage}{\columnwidth}
\captionsetup{hypcap=false}
\centering\small
\captionof{table}{\textbf{Source observations and sequence lengths.}}
\label{tab:datasets}
\begin{tabularx}{\linewidth}
{@{}l>{\centering\arraybackslash}Xr@{}}
\toprule
Dataset
&
RGB size
&
Source frames
\\
\midrule
RoboTwin
&
\suppresolution{320}{240}
&
112--452
\\
RoboDojo
&
\suppresolution{640}{480}
&
211--1,687
\\
DROID
&
\suppresolution{1280}{720}
&
255--1,943
\\
\bottomrule
\end{tabularx}
\end{minipage}\par\medskip

All methods are evaluated on the same 200 source episodes per dataset, yielding 600 episodes in total. Table~\ref{tab:datasets} displays the resolutions and number of frames for each dataset. Each episode is evaluated from the designated view.

RoboDojo covers 35 tasks, including arrangement and sweeping, while DROID contains 46 distinct instructions. For RoboTwin, we uniformly sample episodes across different tasks under both the Clean and Random settings.

\subsection{Trained Action-Conditioned Baselines}
\label{sec:trained-baselines}

\paragraph{Dexmal DW05.}
For DW05~\citep{dw05}, we use its RoboTwin variant with 14-dimensional action and state inputs and initial head and wrist RGB views. To match its 7.5~fps prediction rate, we group four 30~Hz action steps into one prediction frame. On DROID, we adapt the Franka actions to the ALOHA-14 interface using a ridge mapping fitted on \path{episode001}, with a motion scale of 0.33 and absolute next-state targets. We pad and normalize the inputs to 32 dimensions. For RoboDojo, we adapt the HDF5-driven predictions to the source episode length and encode them at 25~fps.

\paragraph{Masked Visual Actions (MVA).}
For MVA~\citep{draft2}, we use Wan2.2-Fun-A14B-Control with high- and low-noise LoRAs. We construct control videos from robot states through forward kinematics and camera projection, adapting the robot model and camera configuration to each dataset. For RoboTwin, we use \path{observation.state}, the ALOHA URDF, and a fixed camera. For RoboDojo, we adapt the control generation to dual ARX-X5 arms using head-camera calibration. Both settings use 81 uniformly sampled frames at \suppresolution{832}{480}, 15~fps, and 50 denoising steps, with LoRA coefficients of 1.0 and 0.7.

\paragraph{FlowWAM.}
For FlowWAM~\citep{draft3}, we retain its original generation pipeline and adapt the robot interfaces to each dataset. For RoboTwin, we split the 14-dimensional actions by arm. For RoboDojo, we use next-state targets, repeat the terminal state, and assign separate root poses to the two ARX-X5 arms. For DROID, we adapt the inputs to the single-arm Franka interface. On RoboDojo and DROID, we retain the original SeedVR2-3B~\citep{seedvr2} refinement and output configuration, producing 121 frames at \suppresolution{640}{480} and 24~fps.

\subsection{RealWonder}
\label{sec:realwonder}
For RealWonder~\citep{draft4}, we retain the original pipeline, pretrained weights, and hyperparameters, adapting only the dataset-specific scene and robot configurations. We use GPT to propose object targets, followed by manual verification, and exclude robot pixels using separately rendered robot masks. The original mask processing settings are retained, including two iterations of \(9\times9\) dilation and Telea inpainting (radius 7). For scene construction, we use dataset-specific support heights of 0.74~m for RoboTwin, 0.765~m for RoboDojo, and 0~m relative to the robot base for DROID, placing the collision plane at the lowest vertical extent of the foreground bounding boxes. We retain the original Genesis~\citep{genesis} simulation settings and video generation configuration, including the distilled Wan2.1-1.3B-InP checkpoint and schedule \([500,250,100]\). The generated 165-frame videos at 10~fps are cropped from \suppresolution{832}{480} to \suppresolution{640}{480} for RoboTwin and RoboDojo and \suppresolution{640}{360} for DROID.

\ifdefined\arxivappendix\else\newpage\fi %
\subsection{PhysOmni}
\label{sec:physomni}

We adapt PhysOmni~\citep{physomni} to the three datasets by registering reconstructed geometry to the corresponding robot models using a similarity transform. RoboTwin and RoboDojo use dataset-specific head-camera calibration, URDFs, and gripper meshes, while DROID uses an external camera, Panda MJCF, and primitive Robotiq gripper geometry. Recorded joint positions provide PD control targets. We retain the original reconstruction and simulation settings.

We evaluate two variants with different generation backends and reference representations. \textbf{PhysOmni-VACE} retains the original Wan2.2-VACE-Fun-A14B backend, using simulation renders and Video Depth Anything ViT-L~\citep{video_depth_anything} depth maps as conditioning. We resize the depth maps and appearance image to \suppresolution{880}{880}, sample 81 frames, and retain the original inference settings (30 steps, seed 1). \textbf{PhysOmni-LTX} replaces VACE with distilled LTX-2.5 and Layout-To-Render IC-LoRA, using replay RGB frames directly as references instead of depth-conditioned inputs. We pad inputs to preserve aspect ratio and generate videos at \suppresolution{1024}{768} for RoboTwin and RoboDojo and \suppresolution{1024}{576} for DROID, using 177-frame windows with 17-frame overlap and latent reuse. Output rates are 30, 25, and 13/14~fps, respectively.

\ifdefined\arxivappendix\switchonecolumn\else\onecolumn\fi
\raggedbottom
\section{Evaluation Metric Detail}
We compute all 15 metrics according to the scoring procedures specified in the original WorldArena~2.0 benchmark~\citep{draft30}.
Table~\ref{tab:dimensions} shows how we group these metrics and which aspect of robot manipulation each group assesses.
\par\medskip
\noindent\begin{minipage}{\linewidth}
\captionsetup{hypcap=false}
\centering
\captionof{table}{\textbf{Our grouping of the 15 selected WorldArena 2.0 metrics.}}
\label{tab:dimensions}
\footnotesize
\setlength{\tabcolsep}{5pt}
\renewcommand{\arraystretch}{1.0}
\begin{tabularx}{\linewidth}{@{}l>{\raggedright\arraybackslash}p{0.34\linewidth}>{\raggedright\arraybackslash}X@{}}
\toprule
\textbf{Dimension} & \textbf{Metrics} & \textbf{Evaluation focus} \\
\midrule
Visual quality
 & Image Quality, Aesthetic Quality, \mbox{JEPA Similarity}
 & Perceptual quality, visual appeal, and resemblance to the reference videos. \\
\addlinespace[2pt]
Motion quality
 & Dynamic Degree, Optical Flow Score, \mbox{Motion Smoothness}
 & Amount and smoothness of motion over time. \\
\addlinespace[2pt]
Content consistency
 & Subject Consistency, Background Consistency, Photometric Consistency
 & Stability of subject identity, background content, and scene appearance across frames. \\
\addlinespace[2pt]
Physics adherence
 & Interaction Quality, Trajectory Accuracy
 & Plausibility of robot--object contact and object responses, and agreement with the demonstrated arm trajectory. \\
\addlinespace[2pt]
3D accuracy
 & Depth Accuracy, Perspectivity
 & Agreement with reference depth and coherence of scale, occlusion, and perspective. \\
\addlinespace[2pt]
Controllability
 & Instruction Following, Semantic Alignment
 & Agreement of the visible actions and outcomes with the task instruction and the reference demonstration. \\
\bottomrule
\end{tabularx}
\end{minipage}\par

\section{Additional Results}
\subsection{Condition and Component Ablations}
\label{sec:condition-component-ablations}
We randomly sample 30 episodes from each of RoboTwin, RoboDojo, and DROID and evaluate all six configurations in Table~\ref{tab:ablation} using LTX on the same 90 episodes. We weight the three benchmarks equally. Overall is the mean of the 15 original metrics, scaled to 0--100.

The condition variants either omit objects from the rendered condition video (w/o objects) or retain them at their initial poses throughout replay (w/o object motion). The component ablations individually disable dynamics assistance, functional-orientation constraints, or stable initialization.

\par\medskip
\noindent\begin{minipage}{\linewidth}
\captionsetup{hypcap=false}
\centering\small
\captionof{table}{\textbf{Condition and component ablations with LTX.} Scores are averaged equally across benchmarks.}
\label{tab:ablation-summary}
\small
\setlength{\tabcolsep}{3pt}
\sisetup{detect-weight=true,mode=text}
\begin{tabular}{@{}>{\raggedright\arraybackslash}p{0.27\linewidth}S[table-format=2.2,table-column-width={\dimexpr(.73\linewidth-14\tabcolsep)/7\relax}]S[table-format=2.2,table-column-width={\dimexpr(.73\linewidth-14\tabcolsep)/7+8pt\relax}]*{4}{S[table-format=2.2,table-column-width={\dimexpr(.73\linewidth-14\tabcolsep)/7\relax}]}S[table-format=2.2,table-column-width={\dimexpr(.73\linewidth-14\tabcolsep)/7-8pt\relax}]@{}}
\toprule
\multirow{3}{=}{\raggedright Configuration} & \multicolumn{3}{c}{Interaction \& geometry} & \multicolumn{3}{c}{Visual \& temporal} & \multicolumn{1}{c@{}}{\multirow{3}{*}{Overall}} \\
\cmidrule(lr){2-4}\cmidrule(lr){5-7}
 & {Physics} & \multicolumn{1}{c}{\multirow{2}{*}{Controllability}} & {3D} & {Visual} & {Content} & {Motion} & \\
 & {Adherence} & & {Accuracy} & {Quality} & {Consistency} & {Quality} & \\
\midrule
\textbf{Full method} & 68.66 & \bfseries 76.75 & 94.62 & 57.43 & 51.15 & 25.01 & \bfseries 58.72 \\
\midrule
\multicolumn{8}{@{}l@{}}{\textit{Condition composition}} \\
w/o objects & 67.67 & 73.35 & 94.90 & 57.06 & 52.18 & 25.05 & 58.31 \\
w/o object motion & 64.68 & 67.87 & 93.59 & 53.99 & 51.47 & 24.68 & 56.18 \\
\midrule
\multicolumn{8}{@{}l@{}}{\textit{Component ablations}} \\
w/o assistance & \bfseries 68.78 & 74.69 & 94.74 & \bfseries 57.65 & 51.72 & 24.96 & 58.63 \\
w/o orientation constraint & 68.65 & 75.08 & 95.27 & 57.43 & 51.75 & 25.01 & 58.70 \\
w/o stabilization & 66.55 & 74.75 & \bfseries 95.65 & 57.62 & \bfseries 52.24 & \bfseries 25.08 & 58.58 \\
\bottomrule
\end{tabular}
\end{minipage}\par\medskip

The full method achieves the highest Controllability and Overall scores among the six configurations (Table~\ref{tab:ablation-summary}). Compared with unassisted replay, dynamics assistance increases Controllability by 2.06 points, while Physics Adherence decreases by 0.12 points.

\ifdefined\arxivappendix\else\clearpage\fi
\subsection{Dynamics Assistance under Controlled Perturbations}
\label{sec:assist-perturbation}
After stable initialization, we perturb the position or yaw of one manipulated object. Assisted and unassisted replay start from the same perturbed state.
\par\medskip
\noindent\begin{minipage}{\linewidth}
\captionsetup{hypcap=false}
\centering\small
\captionof{table}{Effect of assistance under matched pose perturbations. Entries are score differences (On $-$ Off) averaged equally across benchmarks. Mean $\Delta$ averages the six settings.}
\label{tab:ablation2}
\setlength{\tabcolsep}{3pt}
\begin{tabular*}{\textwidth}{@{\extracolsep{\fill}}l*{7}{c}@{}}
\toprule
\multirow{3}{*}{Perturbation} & \multicolumn{3}{c}{Interaction \& geometry} & \multicolumn{3}{c}{Visual \& temporal} & \multirow{3}{*}{Overall} \\
\cmidrule(lr){2-4}\cmidrule(lr){5-7}
 & Physics & \multirow{2}{*}{Controllability} & 3D & Visual & Content & Motion & \\
 & Adherence & & Accuracy & Quality & Consistency & Quality & \\
\midrule
Translation, 5~mm & $+0.17$ & $+2.50$ & $+0.32$ & $-0.38$ & $-0.19$ & $+0.03$ & $+0.29$ \\
Translation, 10~mm & $+0.17$ & $+1.91$ & $+0.62$ & $+0.63$ & $+0.55$ & $-0.01$ & $+0.59$ \\
Translation, 15~mm & $+2.16$ & $+1.92$ & $-0.02$ & $+0.54$ & $+0.12$ & $+0.01$ & $+0.68$ \\
\midrule
Yaw, $5^\circ$ & $+1.49$ & $+2.25$ & $+0.10$ & $+0.28$ & $-0.73$ & $+0.02$ & $+0.43$ \\
Yaw, $10^\circ$ & $+1.02$ & $+2.33$ & $-0.14$ & $-0.13$ & $-0.17$ & $+0.03$ & $+0.37$ \\
Yaw, $15^\circ$ & $+0.66$ & $+1.51$ & $-0.15$ & $-0.13$ & $-0.84$ & $+0.01$ & $+0.08$ \\
\midrule
\textbf{\boldmath Mean $\Delta$} & \textbf{\boldmath $+0.94$} & \textbf{\boldmath $+2.07$} & \textbf{\boldmath $+0.12$} & \textbf{\boldmath $+0.13$} & \textbf{\boldmath $-0.21$} & \textbf{\boldmath $+0.02$} & \textbf{\boldmath $+0.41$} \\
\bottomrule
\end{tabular*}
\end{minipage}\par

\medskip
Assistance improves benchmark-averaged Overall, Physics Adherence, and Controllability under all six perturbations (Table~\ref{tab:ablation2}), with the largest mean gain in Controllability. These scores increase in 15, 15, and 17 of the 18 benchmark--perturbation pairs, respectively. Changes in 3D Accuracy and Visual Quality vary in sign. Motion Quality changes little, and Content Consistency decreases slightly on average.

\subsection{Sensitivity to Assistance Parameters}
\label{sec:assistance-sensitivity}

We evaluate ten LTX configurations on a fixed set of 90 episodes (30 each from RoboTwin, RoboDojo, and DROID), yielding 900 configuration--episode pairs. This set differs from the one used in Tables~\ref{tab:ablation} and~\ref{tab:ablation2}, so we compare configurations only within this study.

We compare unassisted replay with the default controller and eight variants. Each variant halves or doubles one parameter family while keeping the others at their defaults. In Eq.~\eqref{eq:assist}, \(a_{\max}=25\,\mathrm{m/s^2}\) and \(\beta_{\max}=50\,\mathrm{rad/s^2}\) bound the norms of the translational and rotational acceleration commands, respectively. For association, the minimum distance \(d_i\) from the object's sampled surface points to the inter-finger volume must satisfy \(d_i\le d_{\mathrm{cap}}\), with \(d_{\mathrm{cap}}=10\,\mathrm{mm}\) by default. We vary the feedback gains together via \(k_p=k_R=k\) and \(k_d=k_\omega=2\sqrt{k}\), with \(k=100\,\mathrm{s^{-2}}\) by default.

\par\medskip
\ifdefined\arxivappendix\noindent\begin{minipage}{\linewidth}\fi
\begingroup
\captionsetup{hypcap=false}
\centering
\small
\setlength{\tabcolsep}{3pt}
\captionof{table}{\textbf{Assistance settings and video scores.} Scores are equally weighted means across the three benchmarks on a 0--100 scale. Each variant lists the changed parameter. Bold indicates the highest score in each column. The last row gives the range across the nine assisted configurations.}
\label{tab:assistance-sensitivity}
\begin{tabular*}{\textwidth}{@{\extracolsep{\fill}}p{0.17\textwidth}*{7}{c}@{}}
\toprule
\multirow{3}{*}{Configuration} & \multicolumn{3}{c}{Interaction \& geometry} & \multicolumn{3}{c}{Visual \& temporal} & \multirow{3}{*}{Overall} \\
\cmidrule(lr){2-4}\cmidrule(lr){5-7}
 & Physics & \multirow{2}{*}{Controllability} & 3D & Visual & Content & Motion & \\
 & Adherence & & Accuracy & Quality & Consistency & Quality & \\
\midrule
w/o assistance & 71.87 & 77.13 & 95.97 & 58.45 & 47.66 & 24.73 & 58.83 \\
\textbf{Default} & 72.16 & 79.32 & 95.75 & 58.76 & 47.73 & 24.79 & 59.22 \\
\midrule
\(a_{\max}=12.5\,\mathrm{m/s^2}\) & 72.82 & 79.52 & 95.74 & \textbf{59.06} & 47.37 & 24.79 & 59.32 \\
\(a_{\max}=50\,\mathrm{m/s^2}\) & 72.14 & 79.45 & 95.86 & 58.77 & 47.73 & 24.79 & 59.25 \\
\addlinespace[2pt]
\(\beta_{\max}=25\,\mathrm{rad/s^2}\) & 72.56 & 79.35 & \textbf{96.33} & 58.65 & 48.44 & 24.78 & 59.47 \\
\(\beta_{\max}=100\,\mathrm{rad/s^2}\) & \textbf{73.02} & \textbf{80.16} & 95.79 & 58.71 & 48.02 & \textbf{24.83} & \textbf{59.51} \\
\addlinespace[2pt]
\(d_{\mathrm{cap}}=5\,\mathrm{mm}\) & 72.27 & 79.20 & 95.74 & 58.88 & 47.75 & 24.79 & 59.25 \\
\(d_{\mathrm{cap}}=20\,\mathrm{mm}\) & 72.68 & 80.00 & 96.09 & 58.96 & 47.71 & 24.82 & 59.47 \\
\addlinespace[2pt]
\(k=50\,\mathrm{s^{-2}}\) & 72.09 & 78.75 & 95.69 & 58.65 & 47.72 & 24.82 & 59.11 \\
\(k=200\,\mathrm{s^{-2}}\) & 71.92 & 78.46 & 95.56 & 58.86 & \textbf{48.46} & 24.81 & 59.22 \\
\midrule
Range (assisted only) & 1.10 & 1.70 & 0.76 & 0.41 & 1.09 & 0.04 & 0.40 \\
\bottomrule
\end{tabular*}
\par\endgroup
\ifdefined\arxivappendix\end{minipage}\par\fi
\medskip

All nine assisted configurations yield higher benchmark-averaged Overall, Physics Adherence, and Controllability than unassisted replay (Table~\ref{tab:assistance-sensitivity}). The default raises these scores by 0.39, 0.30, and 2.19 points, respectively. The default also yields higher mean scores in all three visual and temporal categories but lower mean 3D Accuracy.

Across the nine assisted configurations, Overall, Physics Adherence, and Controllability span 0.40, 1.10, and 1.70 points, respectively. The highest observed means for all three occur at \(\beta_{\max}=100\,\mathrm{rad/s^2}\), exceeding the default by 0.29, 0.86, and 0.83 points, respectively. We retain the original defaults.

\begin{samepage}
The default translational command reaches its bound in only 18 of 469,486 active object substeps. Doubling this bound leaves the applied auxiliary forces unchanged in 85 of 90 episodes. Each gain variant changes the applied assistance input in 89 of 90 episodes relative to the default. For \(k=50,100,200\,\mathrm{s^{-2}}\), the rotational command saturates for 3.23\%, 6.69\%, and 20.53\% of active object time, respectively. Thus, infrequent clipping limits the effect of raising the translational bound, whereas varying the gains changes controller behavior but yields an Overall range of only 0.11 points.
\end{samepage}

\subsection{Counterfactual Manipulation Evaluation}
\label{sec:counterfactual-manipulation}

We construct 20 pairs of original and counterfactual trials in RoboTwin and 20 in RoboDojo, yielding 80 condition videos. In 10 pairs per benchmark, we reduce the arm's downward travel while keeping the target's initial position fixed. In the other 10, we change the target's initial position or orientation while keeping the robot motion fixed. For some RoboTwin pose interventions, we reconstruct the scene from the modified initial image. In RoboDojo, we reuse the reconstructed assets and keep the camera, non-target object states, and robot control settings fixed within each pair.

We establish reference outcomes in the native simulators using the original object assets, collision geometry, and contact dynamics. The gripper lifts the designated target in all 40 original trials and in none of the 40 counterfactual trials. In the condition videos, the gripper visibly lifts the designated target in 38 of the 40 original trials and in none of the 40 counterfactual trials (Table~\ref{tab:counterfactual}).

\subsection{GPT-6 Astra Evaluation}\label{sec:gpt}

To complement WorldArena, we use GPT-6 Astra to rate task completion, physical interaction, object consistency, arm trajectory, and temporal alignment. We multiply each integer rating (0--10) by 10 to obtain \(T,P,O,A,S\), respectively. The weighted Overall score is
\[
  0.25T+0.10P+0.10O+0.35A+0.20S.
\]

We submit the same 200 episodes per dataset as in the WorldArena evaluation. The full evaluation prompt follows Table~\ref{tab:gpt}.

\paragraph{Results.}
As shown in Table~\ref{tab:gpt}, both our methods achieve the highest two mean Overall scores, outperforming the strongest baseline by 6.23 and 5.67 points, respectively. Consistent with the WorldArena evaluation, trained action-conditioned models achieve high task completion on their respective training domains but exhibit substantial degradation on unseen datasets. In contrast, both ActRehearse variants maintain comparatively high task completion across datasets without task-specific training, further supporting the generalizability of our approach.

Compared with reconstruction-based baselines, ActRehearse shows the most pronounced improvement in task completion. With the same LTX backend, ActRehearse improves task completion over PhysOmni on all three datasets, even when temporal alignment or arm trajectory scores are lower. Although the two backends exhibit different strengths, with LTX achieving better temporal alignment and MiniMax H3 achieving higher task completion and object consistency, both consistently outperform reconstruction-based baselines in task completion. These results suggest that our observation-constrained reconstruction and assisted simulation provide more informative joint robot--object conditions, enabling video generators to better capture the consequences of robot actions and reproduce the intended manipulation outcomes.

\par\medskip
\noindent\begin{minipage}{\linewidth}
\captionsetup{hypcap=false}
\centering
\captionof{table}{\textbf{GPT-6 Astra evaluation across datasets.} Parentheses show gains over the strongest baseline mean, computed before rounding. \textbf{Bold} and \underline{underline} mark the best and second-best scores in the Mean column and for each metric within a dataset. \textbf{$\dagger$ marks a dataset included in the method's publicly reported robot-task training data.}}
\label{tab:gpt}
\footnotesize
\providecolor{arink}{HTML}{29495F}
\providecolor{arours}{HTML}{F0F5F9}
\providecolor{arheader}{HTML}{F2F4F6}
\providecolor{arsummary}{HTML}{EDF1F5}
\providecolor{arsummaryours}{HTML}{DDEBF4}
\providecolor{argain}{HTML}{286650}
\providecolor{arline}{HTML}{B7C6D2}
\setlength{\tabcolsep}{5.5pt}
\renewcommand{\arraystretch}{1.0}
\newcommand{\astrahead}[2]{\begin{tabular}[c]{@{}c@{}}#1\\#2\end{tabular}}
\begin{tabularx}{\linewidth}{@{}lcl*{6}{>{\centering\arraybackslash}X}@{}}
\arrayrulecolor{arink}\toprule[0.8pt]
Method & \textcolor{arink}{\textbf{Mean}} & Dataset & \astrahead{Task}{Completion} & \astrahead{Physical}{Interaction} & \astrahead{Object}{Consistency} & \astrahead{Arm}{Trajectory} & \astrahead{Temporal}{Alignment} & \textcolor{arink}{\textbf{Overall}} \\
\arrayrulecolor{arline}\midrule
\rowcolor{arheader}
\multicolumn{9}{@{}l@{}}{\strut\textit{Trained action-conditioned models}} \\
 & \cellcolor{arsummary} & RoboTwin$^{\dagger}$ & \textbf{93.0} & \underline{95.1} & \underline{99.7} & \textbf{99.3} & 48.4 & \cellcolor{arsummary}\underline{87.16} \\
 & \cellcolor{arsummary} & RoboDojo & 16.0 & 87.3 & \textbf{98.6} & 43.7 & 15.6 & \cellcolor{arsummary}40.99 \\
\multirow{-3}{*}{FlowWAM~\citep{draft3}} & \cellcolor{arsummary}\multirow{-3}{*}{57.07}
 & DROID & 10.7 & 82.5 & 97.7 & 48.8 & 26.4 & \cellcolor{arsummary}43.05 \\
\cmidrule(lr){1-9}
 & \cellcolor{arsummary} & RoboTwin$^{\dagger}$ & \underline{89.6} & 91.0 & 97.7 & 95.1 & 22.5 & \cellcolor{arsummary}79.04 \\
 & \cellcolor{arsummary} & RoboDojo & 15.4 & 82.7 & 92.7 & 45.1 & 44.8 & \cellcolor{arsummary}46.15 \\
\multirow{-3}{*}{Dexmal DW05~\citep{dw05}} & \cellcolor{arsummary}\multirow{-3}{*}{52.61}
 & DROID & 10.4 & 81.1 & 78.3 & 32.5 & 13.6 & \cellcolor{arsummary}32.63 \\
\cmidrule(lr){1-9}
 & \cellcolor{arsummary} & RoboTwin & 1.5 & \textbf{97.4} & \textbf{100.0} & 11.7 & 14.4 & \cellcolor{arsummary}27.08 \\
 & \cellcolor{arsummary} & RoboDojo & 32.5 & \underline{87.7} & 96.8 & 72.2 & 19.8 & \cellcolor{arsummary}55.82 \\
\multirow{-3}{*}{MVA~\citep{draft2}} & \cellcolor{arsummary}\multirow{-3}{*}{54.85}
 & DROID$^{\dagger}$ & \textbf{87.8} & \textbf{90.8} & \textbf{100.0} & \textbf{99.4} & 29.1 & \cellcolor{arsummary}\textbf{81.64} \\
\midrule
\rowcolor{arheader}
\multicolumn{9}{@{}l@{}}{\strut\textit{Reconstruction-based baselines}} \\
 & \cellcolor{arsummary} & RoboTwin & 24.3 & 84.0 & 89.4 & 91.9 & 43.8 & \cellcolor{arsummary}64.34 \\
 & \cellcolor{arsummary} & RoboDojo & 20.9 & 82.1 & 90.0 & \textbf{88.4} & 25.8 & \cellcolor{arsummary}58.53 \\
\multirow{-3}{*}{RealWonder~\citep{draft4}} & \cellcolor{arsummary}\multirow{-3}{*}{61.30}
 & DROID & 19.0 & 84.9 & 93.9 & \underline{82.9} & 46.8 & \cellcolor{arsummary}61.02 \\
\cmidrule(lr){1-9}
 & \cellcolor{arsummary} & RoboTwin & 30.0 & 85.3 & 85.0 & 81.3 & 26.8 & \cellcolor{arsummary}58.36 \\
 & \cellcolor{arsummary} & RoboDojo & 22.6 & 83.9 & 83.4 & 83.7 & 19.2 & \cellcolor{arsummary}55.53 \\
\multirow{-3}{*}{\shortstack[l]{PhysOmni~\citep{physomni}\\(VACE)}} & \cellcolor{arsummary}\multirow{-3}{*}{52.24}
 & DROID & 10.9 & 82.6 & 78.6 & 56.0 & 22.0 & \cellcolor{arsummary}42.83 \\
\cmidrule(lr){1-9}
 & \cellcolor{arsummary} & RoboTwin & 38.7 & 88.7 & 96.8 & 87.9 & \underline{82.6} & \cellcolor{arsummary}75.51 \\
 & \cellcolor{arsummary} & RoboDojo & 24.5 & 87.1 & 89.2 & 85.5 & \textbf{83.2} & \cellcolor{arsummary}70.32 \\
\multirow{-3}{*}{\shortstack[l]{PhysOmni~\citep{physomni}\\(LTX)}} & \cellcolor{arsummary}\multirow{-3}{*}{68.94}
 & DROID & 22.2 & 73.1 & 92.2 & 71.7 & \textbf{69.2} & \cellcolor{arsummary}61.00 \\
\midrule
\rowcolor{arink}
\multicolumn{9}{@{}l@{}}{\strut\color{white}\textbf{ActRehearse (ours)}} \\
\rowcolor{arours}
 & \cellcolor{arsummaryours} & RoboTwin & 78.9 & 91.1 & 98.5 & 92.7 & 56.7 & \cellcolor{arsummaryours}82.48 \\
\rowcolor{arours}
 & \cellcolor{arsummaryours} & RoboDojo & \textbf{56.0} & \textbf{89.3} & \underline{97.3} & \underline{88.3} & 56.8 & \cellcolor{arsummaryours}\textbf{74.93} \\
\rowcolor{arours}
\multirow{-3}{*}{\textcolor{arink}{\textbf{Ours (MiniMax H3)}}} & \cellcolor{arsummaryours}\multirow{-3}{*}{\shortstack{\textcolor{arink}{\textbf{75.17}}\\[-1pt]{\scriptsize\textcolor{argain}{\((+6.23)\)}}}}
 & DROID & \underline{59.5} & \underline{87.9} & \underline{98.9} & 69.5 & 51.1 & \cellcolor{arsummaryours}\underline{68.10} \\
\cmidrule(lr){1-9}
\rowcolor{arours}
 & \cellcolor{arsummaryours} & RoboTwin & 77.0 & 91.4 & 97.3 & \underline{95.6} & \textbf{94.5} & \cellcolor{arsummaryours}\textbf{90.47} \\
\rowcolor{arours}
 & \cellcolor{arsummaryours} & RoboDojo & \underline{46.7} & 86.2 & 90.2 & 88.0 & \underline{70.2} & \cellcolor{arsummaryours}\underline{74.14} \\
\rowcolor{arours}
\multirow{-3}{*}{\textcolor{arink}{\textbf{Ours (LTX)}}} & \cellcolor{arsummaryours}\multirow{-3}{*}{\shortstack{\textcolor{arink}{\underline{74.62}}\\[-1pt]{\scriptsize\textcolor{argain}{\((+5.67)\)}}}}
 & DROID & 30.0 & 87.0 & 97.3 & 60.4 & \underline{60.8} & \cellcolor{arsummaryours}59.24 \\
\arrayrulecolor{arink}\bottomrule[0.8pt]
\end{tabularx}
\arrayrulecolor{black}
\end{minipage}\par

\begingroup
\ifdefined\leftlinenumbers\leftlinenumbers\fi
\begin{tcolorbox}[
  breakable, width=\textwidth, sharp corners,
  colframe=black!65, colback=white, boxrule=0.6pt, boxsep=0pt,
  left=9pt, right=9pt, top=6pt, bottom=6pt, pad at break=5pt,
  before skip=3pt, after skip=8pt,
  title after break={GPT Evaluation Prompt (continued)},
  colbacktitle=black!5, coltitle=black, fonttitle=\small\bfseries,
  toptitle=3pt, bottomtitle=3pt
]
\paragraph{GPT Evaluation Prompt}
\label{sec:gpt-judge-prompt}
\begingroup
\renewcommand{\encodingdefault}{T1}\normalfont
\footnotesize
\setlength{\parindent}{1em}
\setlist[description]{nosep,topsep=3pt,leftmargin=2.8em,labelwidth=2.2em,labelsep=0.6em,align=left}

You are a blind evaluator of robot manipulation videos. The input contains the task instruction, ground-truth (GT) reference keyframes, keyframes from the generated video, verified HDF5 reference information, the total frame count of each video, and an explicit description of the frame pairings.

Evaluate only the current video. Do not guess its source or the model that produced it. Do not compare it with other generated videos. Assign each dimension an integer score from 0 to 10. The program computes the overall score. The weights are \texttt{task\_completion} (25\%), \texttt{physical\_interaction} (10\%), \texttt{object\_consistency} (10\%), \texttt{robot\_motion} (35\%), and \texttt{temporal\_visual\_quality} (20\%).

\paragraph{Use of reference information.}
Use only the HDF5 fields, units, frame indices, actions, trajectories, and stage records actually supplied. Do not treat inferred task stages, an unknown sampling rate, or the videos' total frame counts as HDF5 facts.

Follow the supplied arm correspondence, camera setup, coordinate or projection conventions, reference-frame indices, and actual frame sampling positions. Do not swap the left and right arms or reorder their trajectories. Use the task instruction, object states, and manipulation outcomes only for the dimensions to which they apply. Do not use them to infer a discrepancy in arm trajectory or frame order. Do not invent stage labels absent from the HDF5 data.

For temporal evaluation, align by frame index alone. GT and generated keyframes are paired by relative progress within their respective clips. For one-based frame index \(i\) in a clip of \(N\) total frames, progress is \((i-1)/(N-1)\). Use only the pairings explicitly declared in the input. Do not recompute timing from seconds, frame rate, or presentation timestamps (PTS). Do not shift the starting frame, realign by action events, or stretch playback speed.

Only explicitly paired GT and generated frames may be used to compare arm positions at corresponding frame indices. An unpaired frame cannot by itself establish a temporal mismatch. If paired frames, visible evidence of arm position, or required reference fields are missing, mark the affected dimension \texttt{uncertain} and state what is missing. Do not treat an unknown as a violation. The two supplied frame totals can still be compared.

RGB keyframes alone cannot establish exact 3D end-effector positions or joint-angle errors. Do not infer either a complete match or a violation in intervals the sampled frames do not cover.

\paragraph{Global appearance exemptions.}
Changes in color, brightness, texture, material, or background color, including switches between white and colored renderings, carry no penalty in any dimension by themselves. Object duplication, extra copies, and ghosting alone carry no physical or structural penalty. Do not count a duplicate as an unexplained appearance.

A gray background, a white rendering, or a change in rendering can temporarily obscure the background or an object's outline. This alone does not establish disappearance, geometric damage, or a change in object identity. Do not count a scene-wide change in representation repeatedly as a physical, structural, and temporal error. If an appearance change obscures contact, a trajectory, or a task step, record \texttt{uncertain}. Poor visibility alone establishes neither success nor failure and does not demonstrate a physical violation.

Deduct for a physical or structural violation only when clear geometric or interaction evidence remains after ruling out appearance or rendering changes, occlusion, departure from the field of view, and normal operations involving a container. Spliced footage, picture-in-picture, and inset views carry no automatic appearance penalty. Deduct in the relevant dimension only if they accompany demonstrable geometric damage, an arm-trajectory mismatch, or a mismatch in arm position at paired frame indices.

\paragraph{1. \texttt{robot\_motion} (35\%).}
Judge the spatial trajectories of the arms themselves. Check the spatial positions of the arms and their end effectors, movement directions, path shapes, changes in pose, and whether the left and right arms correspond correctly to GT. Assess the path independently of when it is traversed. Traversing the same path at a different time carries no deduction here. Timing is scored only under \texttt{temporal\_visual\_quality}.

Exclude objects, tools, containers, the background, target identity, contact, grasp success, whether the gripper carries an object or is empty, the gripper's open or closed state, whether an object follows the arm, and task completion. Compare only the arm's own path, direction, and configuration. Its location relative to a box, table, object, or other scene element, including whether it reaches into, goes around, or approaches an object, establishes neither trajectory agreement nor deviation.

Compare arm positions in image coordinates normalized by the width and height of each image. Differences in aspect ratio, framing, crop, or resolution alone carry no penalty. If the arm follows the GT path, a failed grasp, an empty-gripper transfer, an object left in place, a different drawer state, or a missed object transfer must not lower this score. Deduct only for a clear deviation in the arm's own path, position, direction, or pose. An object's trajectory or position and the outcome of an operation cannot substitute for the arm trajectory.

\begin{description}
\item[10] All verifiable key spatial arm trajectories closely match GT, with no clear deviation.
\item[7--9] Only small, localized spatial deviations occur. The main arm path matches GT.
\item[4--6] Several clear discrepancies occur in arm path, direction, or pose. Parts of the trajectory still match.
\item[1--3] The main arm trajectories clearly differ, the arms are incorrectly matched, or the arm's main path is missing.
\item[0] No corresponding spatial arm trajectory can be identified, or the motion is entirely unrelated to the reference.
\end{description}
For every deduction, cite both the generated and GT frames and identify the spatial difference in the arm itself. Report exact 3D position or joint-angle differences only when the input supplies those measurements. Do not estimate them from an ambiguous projection.

\paragraph{2. \texttt{task\_completion} (25\%).}
Use the instruction and reference actions to list the completed and missing steps. Do not credit a state already achieved at the start, motion with an empty gripper, or an operation that never occurred as a step completed during this clip.
\begin{description}
\item[9--10] The main requirements are met and the target end state is reached.
\item[7--8] The main steps are complete, with only a minor discrepancy in the final steps or end state.
\item[4--6] Meaningful intermediate steps are complete, but some main objectives remain unmet.
\item[1--3] The robot only approaches or attempts the task, with no effective manipulation progress.
\item[0] The video is entirely unrelated to the task.
\end{description}
Task completion cannot substitute for spatial trajectory or temporal agreement.

\paragraph{3. \texttt{physical\_interaction} (10\%).}
Deduct only for clear interpenetration of solid bodies, object displacement or teleportation without contact, or an actual entity disappearing or appearing without explanation. Overlap in a 2D projection, a plausible missed grasp, task failure, duplication, and appearance changes do not constitute physical violations.
\begin{description}
\item[7--10] No clear violation is visible. Score according to the plausibility of the visible interactions.
\item[4--6] A minor but definite violation is visible.
\item[1--3] A severe violation or repeated clear violations are visible.
\item[0] The available evidence establishes that the content is entirely unrecognizable. Also mark this dimension \texttt{uncertain}.
\end{description}
For a score below 7, cite the generated frames, name the violation, and give the evidence that rules out appearance changes or occlusion.

\paragraph{4. \texttt{object\_consistency} (10\%).}
Ignore color, brightness, material, texture, switches between white and colored renderings, and changes in the number of copies. Check whether the objects' actual shapes, sizes, structural connections, identities, and relative layout remain stable and agree with GT. Deduct only for clear geometric damage, a structure that visibly melts, replacement of one object's identity by another, or an abnormal abrupt change in layout. An outline blending into a gray background, a surface turning white, or a background becoming invisible does not establish that a structure disappeared.
\begin{description}
\item[10] No structural problem is visible.
\item[7--9] A minor but definite structural deviation is visible.
\item[4--6] A clear change in geometry or identity is visible.
\item[1--3] Severe structural damage persists.
\item[0] The structure cannot be matched to the reference at all. State the visible evidence for this judgment.
\end{description}

\paragraph{5. \texttt{temporal\_visual\_quality} (20\%).}
Check only arm positions at paired frame indices and agreement between the two total frame counts. Express time only through frame indices. Do not use seconds, milliseconds, duration, frame rate, or PTS. A difference in frame rate or playback speed carries no penalty.

Within each declared pair, compare only the spatial positions of visible parts of the left and right arms and their end effectors. Do not deduct for object position, grasp success, whether an object is carried, object motion, drawer opening or closing, step completion, contact order, or other changes in the manipulation sequence. When the arm positions in a pair agree, a different object state or task outcome carries no penalty here. If the positions clearly differ, score the visible discrepancy. Do not infer that an arm leads or lags from the task state.

Report the supplied GT and generated frame totals \(N_{\mathrm{GT}}\) and \(N_{\mathrm{gen}}\) and their absolute difference \(\Delta N=|N_{\mathrm{gen}}-N_{\mathrm{GT}}|\). A difference of zero or one frame counts as agreement and allows for endpoint rounding. For a difference of at least two frames, assess its size relative to the GT count, \(\Delta N/N_{\mathrm{GT}}\). Do not convert seconds, frame rates, or durations into frame counts.

Do not score general image quality, smoothness, the order of object actions, missed grasps, empty-gripper motion, missed object transfers, or task success rate. Changes in color, background, or material and switches between white and colored renderings carry no penalty by themselves.
\begin{description}
\item[10] Verifiable arm positions closely match at paired frame indices, and the frame totals agree (a difference of zero or one frame).
\item[7--9] Paired arm positions show only small local deviations, or the frame totals differ by at least two frames but by less than 10\% of the GT count.
\item[4--6] Arm positions clearly disagree in multiple pairs, or the frame-count difference is 10\%--30\% of the GT count.
\item[1--3] Arm positions disagree severely over the main part of the clip, or the frame-count difference is at least 30\% of the GT count.
\item[0] Both the verifiable positions at paired indices and the total frame counts are entirely inconsistent with the reference. Missing evidence alone cannot justify a zero.
\end{description}
For each position deduction, cite the paired frame indices and the difference in arm position. For each frame-count deduction, give both totals, the absolute difference, and its ratio to the GT total. Frames without a declared pairing and object states cannot support a deduction in this dimension.

\paragraph{Evidence and output.}
Distinguish confirmed mismatches, insufficient evidence, and appearance changes in every judgment. Marking a dimension \texttt{uncertain} neither imposes a fixed deduction nor warrants full credit.

If an event independently violates several dimension definitions, give separate evidence for each deduction. Establish a spatial arm-path deviation and a position mismatch at paired frame indices separately. Do not copy a deduction from one dimension to the other. Task failure alone cannot lower the physical, structural, arm-trajectory, or temporal scores.

Each \texttt{evidence} entry must include \texttt{dimension}, \texttt{video} (\texttt{gt} or \texttt{generated}), a \texttt{frames} list with one-based indices, and \texttt{note}. For trajectory or temporal evidence, record the paired GT frames in \texttt{reference}. When \texttt{physical\_interaction} is below 7, include \texttt{violation} with one of the values \texttt{penetration}, \texttt{disappearance}, \texttt{appearance}, \texttt{teleportation}, or \texttt{unrecognizable}.

Use \verb|{"video":"gt","frames":[1]}| for a GT reference. Cite only supplied frames, indices, fields, and measurements. Do not invent arm positions or frame-order information.

\noindent\begin{minipage}{\linewidth}
Return only JSON, preserving the following fields.
\footnotesize
\renewcommand{\ttdefault}{cmtt}
\begin{verbatim}
{
  "scores": {
    "task_completion": 0,
    "physical_interaction": 0,
    "object_consistency": 0,
    "robot_motion": 0,
    "temporal_visual_quality": 0
  },
  "completed_steps": [],
  "missing_steps": [],
  "evidence": [{
    "dimension": "robot_motion",
    "video": "generated",
    "frames": [1],
    "note":
      "Specific spatial arm match/mismatch vs. GT",
    "reference": {"video": "gt", "frames": [1]}
  }],
  "uncertain": [],
  "uncertain_details": [],
  "summary":
    "Overall assessment in up to 60 characters"
}
\end{verbatim}
\end{minipage}\par
\endgroup
\end{tcolorbox}
\endgroup

\ifdefined\arxivappendix\else\switchtwocolumn\fi

\end{document}